\documentclass[a4paper,fleqn]{cas-sc}

\usepackage[numbers,square,comma]{natbib}

\def\tsc#1{\csdef{#1}{\textsc{\lowercase{#1}}\xspace}}
\tsc{WGM}
\tsc{QE}
\providecommand{\doi}[1]{\href{https://doi.org/#1}{doi:#1}}
\begin{document}
\setcitestyle{numbers,square,comma}
\let\WriteBookmarks\relax
\def\floatpagepagefraction{1}
\def\textpagefraction{.001}

% Short title
\shorttitle{Conflict-Aware Fusion for Cancer Prognosis}

% Short authors
\shortauthors{Hussein et al.}

% Main title
\title[mode=title]{Conflict-Aware Neuro-Symbolic Fusion for Interpretable Multi-Omics Cancer Prognosis}

% Authors
\author[1]{Ahmad Hussein}
\cormark[1]
\ead{ahmad.hussein@uts.edu.au}

\author[1]{Mukesh Prasad}
\ead{mukesh.prasad@uts.edu.au}

\author[1]{Ali Braytee}
\ead{ali.braytee@uts.edu.au}

% Affiliation
\affiliation[1]{
    organization={School of Computer Science, University of Technology Sydney},
    city={Sydney},
    postcode={2007},
    state={NSW},
    country={Australia}
}

% Corresponding author
\cortext[1]{Corresponding author}

% Abstract

\begin{abstract}
Multimodal cancer prognostic models integrate molecular and histopathological evidence but often overlook disagreement between modality specific predictions. Such disagreement may contain biologically relevant information, although it can also arise from technical variation and model uncertainty. This study aims to quantify patient level cross-modal disagreement, examine its associations with biological concepts, and evaluate constrained refinement of conflicting evidence. We propose a conflict aware neuro symbolic framework that uses twelve predefined cancer related concepts to guide interpretable representations across five molecular modalities, alongside histopathology embeddings. Modality specific subtype and survival predictions are integrated through Reliability, Confidence and Agreement (RCA) fusion, while high conflict patients undergo bounded deterministic and large language model (LLM)-guided weight refinement. Across four TCGA-derived cancer cohorts, RCA achieved subtype macro F1-scores of 0.390, 0.488, 0.900, and 0.329, and survival C-indices of 0.641, 0.755, 0.753, and 0.617 for breast cancer, glioma, kidney cancer, and lung adenocarcinoma, respectively. Refinement modified fusion weights for 282 of 352 high-conflict survival patients, compared with only one of 368 subtype patients. Survival disagreement decreased modestly for selected patients without consistent improvements in predictive discrimination, while deterministic and LLM-guided variants produced equivalent reported outcomes. Biological concept analysis identified cohort-specific associations between predictive conflict and model derived contributions, including significant inflammation enrichment in kidney survival prognosis (log$_2$FC = 1.00, FDR $<0.001$). These findings demonstrate the feasibility of quantifying and interpreting cross modal disagreement, supporting its investigation as potentially informative evidence rather than treating it solely as noise to be suppressed.

\end{abstract}

% Research highlights

\begin{highlights}
\item Patient level cross modal conflict is quantified across four cancer cohorts.
\item Twelve biological concepts guide interpretable multi omics representations.
\item RCA fusion integrates reliability, confidence and cross modal agreement.
\item Conflict is associated with cancer specific biological processes.
\item Refinement adjusts survival fusion weights, with minimal subtype effects.
\end{highlights}

% Keywords

\maketitle

% Main text

\section{Introduction}
\label{sec:introduction}

Cancer prognosis and patient stratification remain major challenges in precision oncology. Patients diagnosed with the same cancer type can exhibit substantial differences in disease progression, treatment response, and survival outcomes. Such variability reflects the complex interplay of molecular alterations, cellular signalling, tumour microenvironment composition, and intratumoural heterogeneity \cite{hanahan2011,hanahan2022,hoadley2014}. Consequently, understanding cancer behaviour motivates approaches that integrate molecular and morphological information rather than relying solely on individual data modalities \cite{acosta2022,porpoise2022}.
Advances in artificial intelligence (AI), particularly machine learning and deep learning, have facilitated the analysis of heterogeneous cancer data. In computational pathology, weakly supervised and multiple instance learning approaches can extract prognostic information from whole slide histopathology images without requiring exhaustive pixel-level annotations \cite{campanella2019,lu2021}. Similarly, multi omics approaches integrate transcriptomic, epigenomic, genomic, and proteomic measurements to characterise tumour biology and predict clinical outcomes \cite{chaudhary2018,braytee2024}. These developments have motivated multimodal frameworks that combine histopathological and molecular evidence to capture complementary aspects of cancer progression. Existing approaches employ feature concatenation, attention based integration, tensor interactions, and late fusion to support representation learning and outcome prediction \cite{chenTMI2020,porpoise2022,mcat2021}. However, combining information from multiple modalities does not necessarily explain how their individual predictions differ or how conflicting evidence influences the final prediction.
Two important challenges arise when integrating heterogeneous cancer modalities: incomplete data availability and cross modal disagreement. Missing modalities are common in real world cancer datasets, where molecular assays and histopathological images may not be available for every patient. Previous multimodal learning research has explored strategies for integrating partially observed data and maintaining predictive performance under heterogeneous input availability \cite{cheerla2019,acosta2022}. However, missingness and disagreement represent fundamentally different problems. Missingness concerns the absence of information, whereas disagreement occurs when available modalities produce conflicting predictions for the same patient. A framework may accommodate missing inputs without explicitly characterising disagreement among the predictions generated from available modalities. Reliable multimodal analysis therefore benefits from considering both information availability and the consistency of the resulting predictions.

Importantly, disagreement between modality specific predictions should not automatically be regarded as noise or error. Different data types capture partially overlapping aspects of tumour biology at different molecular and spatial scales. For example, bulk transcriptomic measurements may obscure spatially localised immune responses that are visible in histopathological tissue sections \cite{saltz2018}. Similarly, genomic alterations, epigenetic regulation, protein expression, and tissue morphology may reflect different aspects of tumour state and progression. However, prediction-level disagreement may also arise from differences in learned representations, model uncertainty, technical variation, batch effects, sampling bias, and intratumoural heterogeneity \cite{leek2010,dagogo2018}. Consequently, disagreement should not be interpreted as direct evidence of biological discordance. Quantifying conflicting predictions and investigating their biological associations may nevertheless provide insights that are overlooked when inconsistent evidence is simply combined or downweighted.

A further challenge is determining whether patient-level disagreement is associated with identifiable biological processes. Conventional feature attribution methods can identify variables influencing model predictions, but these explanations do not necessarily establish why predictions from different modalities disagree. Biological concepts provide a common interpretive vocabulary for relating heterogeneous molecular features to cancer-related processes. Informed by the Hallmarks of Cancer framework and the Molecular Signatures Database (MSigDB) \cite{hanahan2011,hanahan2022,liberzon2015msigdb}, this study adopts 12 predefined biological concepts representing major aspects of tumour development and progression. These concepts provide a shared basis for examining the biological characteristics associated with conflicting modality predictions. Concept-level analysis may reveal whether high-disagreement patients exhibit associations with particular biological processes rather than uniform patterns across the concept space. Such findings can generate biological hypotheses, although statistical associations alone cannot establish the causes of disagreement.

Despite advances in multimodal cancer modelling, the combined quantification, biological interpretation, and management of patient-level cross-modal disagreement remain comparatively underexplored. Existing frameworks have demonstrated the potential of multimodal representation learning, predictive integration, and methods for handling incomplete observations \cite{cheerla2019,mcat2021}. However, comparatively less attention has been directed towards investigating the biological characteristics associated with conflicting modality-specific predictions. This study therefore aims to develop and evaluate a conflict-aware neuro-symbolic framework that explicitly quantifies patient-level disagreement, investigates its associations with biological processes, and examines how conflicting evidence influences fused survival risk and cancer subtype predictions.

The proposed framework integrates five molecular modalities, comprising RNA sequencing, DNA methylation, somatic copy number variation, microRNA expression, and reverse phase protein arrays, alongside histopathological image representations. Molecular features are mapped to a shared biological concept vocabulary using large language model (LLM) assisted grounding and encoded through concept guided Slot Autoencoders. Modality specific predictions are subsequently combined using a Reliability, Confidence and Agreement (RCA) fusion mechanism, which adaptively weights available evidence according to predictive reliability, confidence, and agreement with the cross modal consensus. Patient level disagreement is quantified separately to identify high conflict cases, for which additional bounded weight refinement is evaluated using deterministic and LLM guided approaches. Concept level enrichment analysis is then used to investigate biological processes associated with elevated disagreement across four TCGA derived cancer cohorts.

The main contributions of this study are summarised as follows:

\begin{itemize}

\item \textbf{Concept guided neuro symbolic representations:}
A shared vocabulary of 12 cancer related biological concepts is integrated with LLM assisted feature mapping and concept guided Slot Autoencoders to support interpretable molecular representations.

\item \textbf{Quantification of patient level conflict:}
Cross modal disagreement is explicitly measured for survival and subtype predictions, enabling the identification and characterisation of high conflict patients across cancer cohorts.

\item \textbf{Reliability, Confidence and Agreement fusion:}
A union safe RCA fusion mechanism adaptively combines available modality predictions while accounting for their reliability, confidence, and agreement with the cross modal consensus.

\item \textbf{Conflict specific weight refinement:}
Bounded deterministic and LLM guided refinement approaches are evaluated for high disagreement patients, with proposed adjustments subject to predefined acceptance constraints.

\item \textbf{Biological investigation of disagreement:}
Concept level enrichment analysis identifies statistical associations between predictive conflict and cancer related biological processes, supporting the investigation of potentially informative disagreement.

\end{itemize}

\section{Related Work}
\label{sec:related_work}

\subsection{Multimodal Integration for Cancer Prognosis and Classification}
\label{sec:related_multimodal}

Multimodal learning has enabled the integration of complementary molecular and histopathological information for cancer prognosis and classification. Pathomic Fusion combines histopathological and genomic representations through structured interactions to support diagnosis and survival prediction~\cite{chenTMI2020}. Building on the potential of joint histology and genomic modelling, PORPOISE extends multimodal survival analysis across multiple cancer types and incorporates attribution-based mechanisms for interpreting morphological and molecular contributions~\cite{porpoise2022}. The Multimodal Co-Attention Transformer (MCAT) takes a different approach, using co-attention to capture relationships between histopathological regions and genomic representations for survival prediction~\cite{mcat2021}. Together, these architectures demonstrate how multimodal interactions can be exploited for prognostic modelling while providing varying degrees of interpretability.

Beyond histopathology and genomic integration, MultiSurv combines heterogeneous clinical and molecular information for long-term cancer survival prediction~\cite{multisurv2021}, while Cheerla and Gevaert developed a pan-cancer prognostic framework incorporating molecular, clinical, and histopathological representations~\cite{cheerla2019}. For multi-omics classification, MOGONET employs modality-specific graph convolutional networks and cross-omics interactions to support patient classification and biomarker identification~\cite{mogonet2021}. Although these approaches differ in their architectures and prediction objectives, their evaluations largely emphasise predictive performance, multimodal integration, or the interpretation of learned features. The extent to which conflicting modality-specific predictions are associated with distinct biological characteristics is not a primary focus of these studies. This motivates examining disagreement as a patient-level analytical outcome alongside multimodal prediction.

\subsection{Robustness to Missing Modalities and Predictive Uncertainty}
\label{sec:related_uncertainty}

Incomplete modality availability remains a practical challenge in multimodal learning. The Multimodal Variational Autoencoder (MVAE) introduced by Wu and Goodman supports inference from different subsets of observed modalities through a product-of-experts formulation~\cite{mvae2018}. SMIL addresses more severe missing-modality conditions using Bayesian meta-learning~\cite{smil2021}. Within cancer prognosis, multimodal dropout has been used to improve the robustness of models when clinical, molecular, or histopathological inputs are unavailable~\cite{cheerla2019}. MultiSurv similarly supports predictions under incomplete modality coverage~\cite{multisurv2021}. These methods address how predictive information can be integrated when some observations are missing, but data availability alone does not describe the consistency of predictions generated from the modalities that remain.

A related research direction concerns predictive uncertainty and the reliability of individual information sources. Evidential deep learning represents classification uncertainty through evidence-based probability distributions~\cite{sensoy2018}, whereas deep ensembles estimate predictive variability across independently trained models~\cite{lakshminarayanan2017}. Trusted Multi-View Classification further demonstrates how evidence from multiple views can be integrated while accounting for uncertainty in the individual predictions~\cite{han2021tmc}. Such developments establish that uncertainty-aware and evidence-level fusion have already received considerable attention. Nevertheless, predictive uncertainty, modality reliability, and cross-modal disagreement describe different properties of multimodal evidence. For cancer prediction, a complementary question is whether patient-specific disagreement can be quantified and related to interpretable biological characteristics. The proposed framework addresses this question while retaining the ability to integrate incomplete modality observations.

\subsection{Explainable AI and Biological Interpretation of Multimodal Predictions}
\label{sec:related_explainability}

Interpreting multimodal predictions requires more than identifying the features contributing to a final model output. Established explainable artificial intelligence (xAI) techniques provide different levels of explanatory information. SHAP estimates feature contributions using a game-theoretic attribution framework~\cite{lundberg2017}, while Integrated Gradients attributes predictions to input features relative to a reference baseline~\cite{sundararajan2017}. Moving beyond individual features, Testing with Concept Activation Vectors (TCAV) evaluates model sensitivity to human-interpretable concepts~\cite{kim2018}. Concept-based explanations are particularly relevant to cancer modelling because they offer a means of relating complex learned representations to broader biological processes.

Interpretability has also been incorporated into multimodal oncology architectures. PORPOISE provides molecular feature attributions and visual explanations of histopathological evidence~\cite{porpoise2022}, whereas MCAT uses learned co-attention relationships to examine interactions between image regions and genomic information~\cite{mcat2021}. These mechanisms help explain predictive behaviour, but identifying influential features or cross-modal interactions does not necessarily explain why different modalities produce conflicting predictions for the same patient. A distinct analytical perspective is therefore to retain modality-specific explanatory information and compare biological concept contributions between patients with high and low predictive disagreement. Our framework combines concept-guided molecular representations with patient-level conflict analysis to examine these associations, complementing approaches that primarily explain individual or fused predictions.

\begin{figure}
    \centering
    \includegraphics[
        width=\linewidth,
        trim=0 2cm 0 0,
        clip
    ]{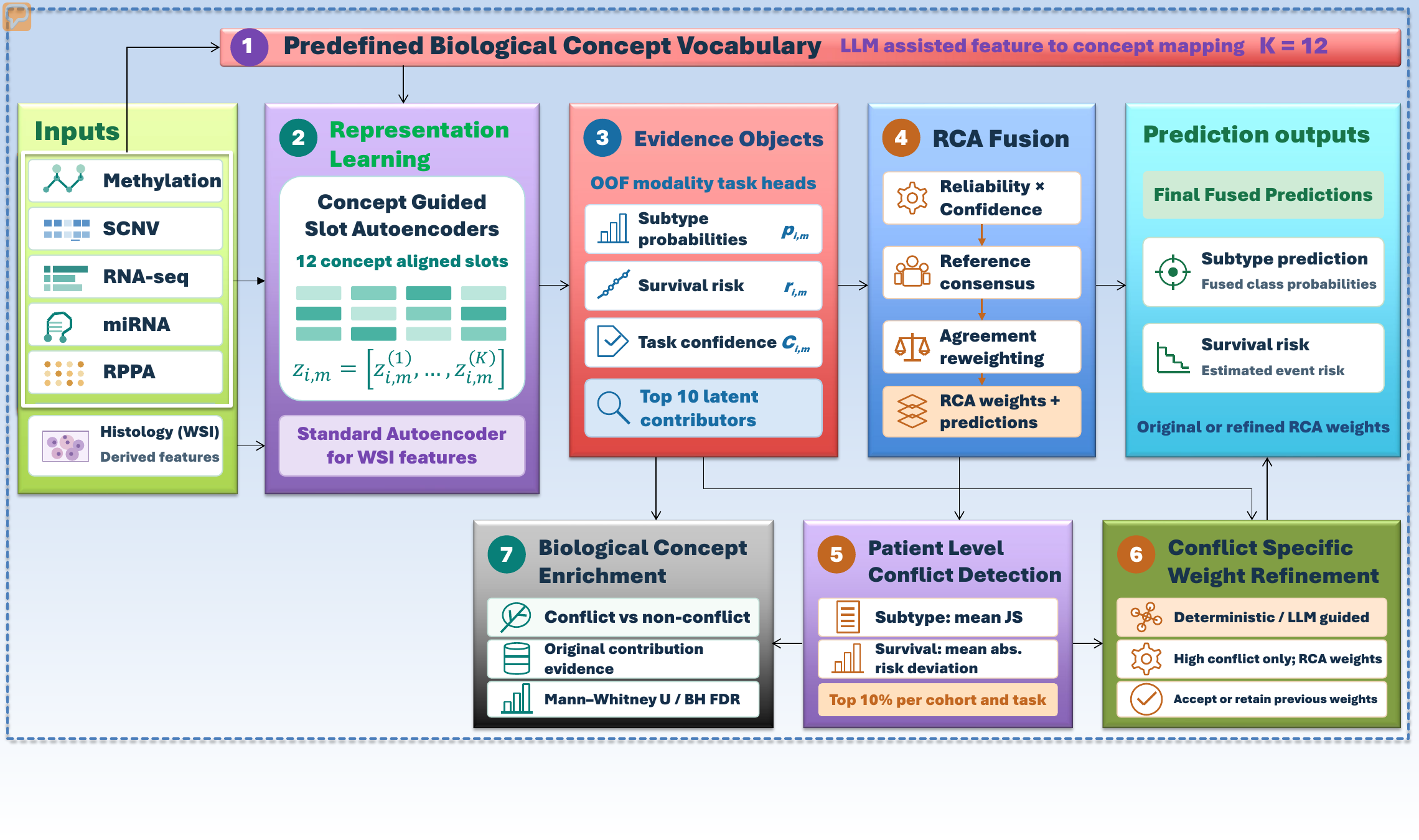}
    \caption{Overview of the proposed conflict aware neuro-symbolic multimodal framework.}
    \label{fig:framework}
\end{figure}

\section{Methodology}
\label{sec:method}

The proposed framework is illustrated in Figure~\ref{fig:framework} and comprises seven interconnected stages. First, a predefined vocabulary of twelve cancer related biological concepts is used to construct modality specific feature dictionaries through large language model (LLM) assisted mapping. Second, concept guided Slot Autoencoders learn molecular representations, while a separate autoencoder provides compact histopathological representations. Third, modality specific supervised task heads generate subtype probabilities, survival risk estimates, predictive confidence scores, and latent feature contributions. Fourth, these predictions are integrated using Reliability, Confidence and Agreement (RCA) fusion. Fifth, disagreement between available modality predictions is quantified to identify patients exhibiting substantial predictive conflict. Sixth, bounded deterministic and LLM guided weight refinement is evaluated for selected conflict cases. Finally, biological concept enrichment examines associations between disagreement and cancer related biological processes using the original feature contribution evidence and conflict group assignments.

The framework separates prediction integration, conflict quantification, and biological investigation. Consequently, disagreement can be examined independently of the subsequent refinement of fusion weights.

\subsection{Biological Concept Dictionary Construction}
\label{sec:dict}

\paragraph{Definition of the biological concept vocabulary.}

To establish a shared biological interpretation framework across the molecular modalities, the proposed approach incorporates a predefined vocabulary of $K=12$ cancer related biological concepts. The vocabulary is informed by the Hallmarks of Cancer framework \cite{hanahan2011,hanahan2022} and the Molecular Signatures Database (MSigDB) Hallmark gene sets \cite{liberzon2015msigdb}. These biological resources provide established descriptions of processes involved in tumour development, progression, and cellular regulation.

The shared concept vocabulary is defined as

\begin{equation}
\mathcal{C}=\{c_1,c_2,\ldots,c_K\},
\qquad K=12,
\label{eq:concept_vocab}
\end{equation}

and comprises immune response, inflammation, cell cycle and proliferation, DNA damage repair, apoptosis, epithelial mesenchymal transition and invasion, hypoxia, angiogenesis, metabolism, chromatin and epigenetics, signal transduction, and cellular stress response.

The selection of twelve concepts represents a compact modelling design intended to capture a range of cancer related biological processes while maintaining a manageable and interpretable concept space. This shared vocabulary allows molecular modalities with different feature dimensions and biological characteristics to be represented using consistent concept categories. The number of concepts is predefined rather than optimised through predictive performance, and the categories are not intended to constitute an exhaustive or mutually independent description of cancer biology.

\paragraph{LLM assisted feature to concept mapping.}

For each molecular modality $m$, let $\mathcal{F}_m$ denote its set of molecular feature identifiers and $\mathcal{C}$ the shared biological concept vocabulary. The feature assignment function is defined as

\begin{equation}
\phi_m:\mathcal{F}_m\rightarrow\mathcal{C},
\label{eq:phi}
\end{equation}

where each molecular feature is assigned to one of the twelve predefined concepts.

The mapping is performed using the OpenAI \texttt{gpt-4.1-mini} model with a temperature setting of $0.0$. Molecular feature identifiers are processed in batches of up to 120 features. The system prompt instructs the model to operate as a strict biomedical labelling engine, using only the permitted biological concepts and returning assignments through structured function calling. For each batch, the user prompt specifies the molecular modality, the twelve permitted concept identifiers, and an indexed list of molecular features. The model is instructed to assign exactly one concept to each feature and return assignments for all supplied indices.

Responses are generated through a predefined function schema, \texttt{label\_chunk}, in which each assignment contains a feature index and its corresponding biological concept identifier. Returned assignments are validated against the requested feature indices and the predefined biological concept vocabulary. Valid assignments are retained, while missing or invalid assignments are identified for targeted retries. The recovery procedure progressively reduces the number of features per request and applies individual feature processing when batch level attempts remain unsuccessful. Successfully mapped features are saved incrementally, and a final coverage check verifies that all features have received valid concept assignments. The procedure raises an error if any assignments remain unresolved. The initial batch requests use a maximum output token limit of 1,600. These constraints are designed to improve assignment completeness and enforce consistency with the predefined vocabulary. However, they do not independently establish the biological correctness of the generated mappings.

\paragraph{Construction of the global biological concept dictionaries.}

Global biological concept dictionaries are constructed for five molecular modalities: DNA methylation, somatic copy number variation (SCNV), RNA sequencing (RNA-seq), microRNA expression (miRNA), and reverse phase protein arrays (RPPA). For each modality, molecular feature identifiers are collected from four TCGA cancer cohorts comprising breast cancer, glioma, lung adenocarcinoma, and kidney cancer. Following feature preprocessing, the union of distinct feature identifiers across the four cohorts is constructed, removing duplicate entries before LLM assisted concept assignment.

Each resulting dictionary maps molecular features to the shared vocabulary of twelve predefined biological concepts. This approach establishes a consistent biological representation across cancer cohorts while accommodating the distinct measurements and feature spaces of individual molecular modalities. By constructing the dictionaries globally rather than independently for each cancer cohort, the framework avoids repeated concept mapping and supports the reuse of biological feature assignments across datasets.

Following construction, the dictionaries are stored and reused without further LLM reassignment during representation learning. The resulting feature mappings define the biological concept masks used to route molecular inputs into their corresponding concept slots, as described in Section~\ref{sec:slotae}. Together, these dictionaries establish a shared neuro-symbolic grounding framework for biologically structured molecular representation learning.

\begin{figure}
    \centering
    \includegraphics[width=1\linewidth]{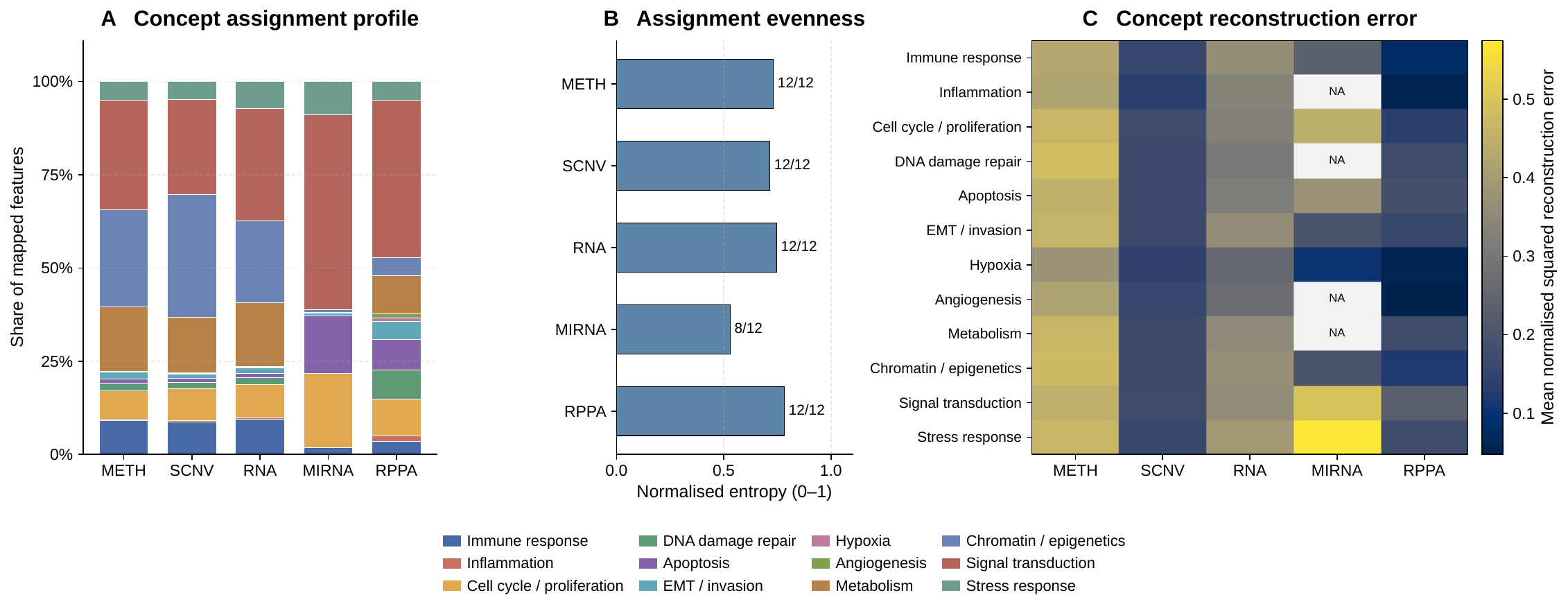}

\caption{Biological concept assignments and Slot Autoencoder reconstruction across five molecular modalities. (A) Proportion of features assigned to each of the twelve biological concepts. (B) Distribution balance of concept assignments, with the number of represented concepts shown for each modality. (C) Average reconstruction error for each concept and modality across the four cancer cohorts. NA indicates that no features were assigned to the corresponding concept.}

    \label{fig:ae_sanity}
\end{figure}

\subsection{Concept Guided Slot Autoencoders and Histology Encoding}
\label{sec:slotae}

\paragraph{Molecular data preparation.}

For each cancer cohort and molecular modality $m$, a separate concept guided Slot Autoencoder (Slot-AE) is trained to learn compact representations organised according to the biological concept dictionary established in Section~\ref{sec:dict}. Across the four cancer cohorts and five molecular modalities, this yields twenty independently trained molecular autoencoders.

Let $X_m \in \mathbb{R}^{N_m \times p_m}$ denote the input matrix for a given cancer and modality, where $N_m$ is the number of patients and $p_m$ is the number of retained molecular features. The cancer index is omitted hereafter for notational simplicity.

For each input matrix, nonfinite numerical values are treated as missing and imputed using feature wise medians, with zero used when a valid median is unavailable. Features exhibiting no variation are removed, and feature identifiers are normalised consistently with the global concept dictionaries. The remaining measurements are standardised to zero mean and unit variance using a standard scaler fitted to the corresponding cohort and modality.

\paragraph{Biological concept routing.}

Unlike a conventional autoencoder that processes all features through a single encoder, the proposed Slot-AE partitions molecular inputs into $K=12$ predefined biological concept groups. The global dictionary provides a fixed feature assignment function $\phi_m$, which determines the concept associated with each molecular feature.

For concept $c_k$, a binary feature mask is constructed as

\begin{equation}
M_{m,k,j} =
\begin{cases}
1, & \phi_m(f_{m,j})=c_k,\\
0, & \text{otherwise},
\end{cases}
\label{eq:concept_mask}
\end{equation}

where $f_{m,j}$ denotes the identifier of molecular feature $j$. Each feature is associated with one concept mask, yielding a nonoverlapping assignment across the twelve biological categories.

For patient $i$, the input to concept slot $k$ is

\begin{equation}
\mathbf{x}_{i,m}^{(k)}
=
\mathbf{x}_{i,m}\odot\mathbf{M}_{m,k},
\label{eq:masked_input}
\end{equation}

where $\odot$ denotes element wise multiplication. The mask retains measurements assigned to the corresponding concept and sets all other feature positions to zero.

When an input feature is absent from the loaded dictionary, the implementation assigns it to the predefined fallback category \texttt{stress\_response} and records the occurrence in the model metadata. The concept assignments are fixed throughout autoencoder training and are not modified through gradient optimisation.

\paragraph{Concept guided latent encoding.}

The total latent dimensionality is determined by the number of retained input features:

\begin{equation}
d_m =
\begin{cases}
512, & p_m > 2000,\\
256, & 500 < p_m \leq 2000,\\
64, & p_m \leq 500.
\end{cases}
\label{eq:dm_rule}
\end{equation}

This predefined dimensionality rule provides greater representational capacity for high dimensional molecular inputs while using more compact representations for lower dimensional modalities.

The latent capacity $d_m$ is distributed approximately equally among the twelve concept slots. Defining

\begin{equation}
d_{m,k}
=
\left\lfloor\frac{d_m}{K}\right\rfloor
+
\mathbb{I}\left(k\leq d_m\bmod K\right),
\label{eq:slot_dimension}
\end{equation}

ensures that $\sum_{k=1}^{K}d_{m,k}=d_m$, where $\mathbb{I}(\cdot)$ denotes the indicator function.

Each concept is processed by a dedicated encoder $E_{m,k}$ consisting of two fully connected hidden layers with ReLU activations, followed by a linear projection to its allocated slot dimensions. The hidden layer width is selected as $\min(1024,\max(256,\lfloor p_m/8\rfloor))$.

The resulting concept specific representation is

\begin{equation}
\mathbf{z}_{i,m}^{(k)}
=
E_{m,k}\left(
\mathbf{x}_{i,m}^{(k)}
\right)
\in\mathbb{R}^{d_{m,k}}.
\label{eq:slot_encoding}
\end{equation}

All twelve slot representations are concatenated to form the molecular latent vector:

\begin{equation}
\mathbf{z}_{i,m}
=
\left[
\mathbf{z}_{i,m}^{(1)};
\mathbf{z}_{i,m}^{(2)};
\ldots;
\mathbf{z}_{i,m}^{(K)}
\right]
\in\mathbb{R}^{d_m}.
\label{eq:slot_latent}
\end{equation}

This architecture preserves an explicit association between latent dimensions and predefined biological concept groups. However, the biological labels specify the feature subsets used for encoding rather than independently validating the biological meaning of each learned latent variable.

\paragraph{Reconstruction architecture and optimisation.}

The Slot-AE employs two complementary reconstruction mechanisms. A global decoder $D_m$ reconstructs the complete molecular input from the concatenated latent representation:

\begin{equation}
\hat{\mathbf{x}}_{i,m}
=
D_m(\mathbf{z}_{i,m}).
\label{eq:global_reconstruction}
\end{equation}

The global decoder contains two fully connected hidden layers with ReLU activations. Its hidden width is defined as $\min(1024,\max(256,\lfloor p_m/10\rfloor))$.

In parallel, twelve concept specific decoders reconstruct the molecular feature space using their corresponding slot representations:

\begin{equation}
\hat{\mathbf{x}}_{i,m}^{(k)}
=
D_{m,k}\left(
\mathbf{z}_{i,m}^{(k)}
\right).
\label{eq:slot_reconstruction}
\end{equation}

Each concept decoder uses a hidden layer with ReLU activation before projecting to the original input dimension. Its hidden width is $\min(512,\max(64,4d_{m,k}))$. Although each concept decoder produces a full dimensional reconstruction, its reconstruction loss is evaluated only over features assigned to that concept.

For a training batch $\mathcal{B}$ containing $B$ patients, the optimisation objective is

\begin{equation}
\mathcal{L}
=
\mathcal{L}_{\mathrm{global}}
+
\lambda_{\mathrm{slot}}
\mathcal{L}_{\mathrm{slot}}
+
\epsilon
\mathcal{L}_{\mathrm{latent}},
\label{eq:slotae_loss}
\end{equation}

where the global reconstruction term is

\begin{equation}
\mathcal{L}_{\mathrm{global}}
=
\frac{1}{Bp_m}
\left\|
X_{\mathcal{B},m}
-
\hat{X}_{\mathcal{B},m}
\right\|_F^2.
\label{eq:global_loss}
\end{equation}

The concept specific reconstruction term is

\begin{equation}
\mathcal{L}_{\mathrm{slot}}
=
\frac{1}{K}
\sum_{k=1}^{K}
\frac{
\left\|
\left(
X_{\mathcal{B},m}
-
\hat{X}_{\mathcal{B},m}^{(k)}
\right)
\odot
\widetilde{M}_{m,k}
\right\|_F^2
}{
\max(1,\|M_{m,k}\|_1)
},
\label{eq:slot_loss}
\end{equation}

where $\widetilde{M}_{m,k}$ denotes the concept mask broadcast across the batch dimension. The denominator normalises the reconstruction error by the number of features assigned to each concept. Consistent with the implementation, this term is not additionally divided by the batch size.

The latent regularisation term is

\begin{equation}
\mathcal{L}_{\mathrm{latent}}
=
\frac{1}{K}
\sum_{k=1}^{K}
\frac{
\left\|
Z_{\mathcal{B},m}^{(k)}
\right\|_F^2
}{
B d_{m,k}
}.
\label{eq:latent_regularisation}
\end{equation}

The objective uses $\lambda_{\mathrm{slot}}=0.35$ and $\epsilon=10^{-6}$. Global reconstruction encourages retention of information from the complete molecular profile, whereas concept specific reconstruction encourages individual slots to preserve information from their assigned feature subsets. Latent regularisation constrains the magnitude of the learned representations.

Training is performed using AdamW with a learning rate of $10^{-3}$, weight decay of $10^{-5}$, and gradient clipping at a maximum norm of $5.0$. Each model is trained for up to 120 epochs using batches of 64 patients. Following cohort level standardisation, approximately 15\% of patients, with a minimum of 50, are randomly allocated to an autoencoder validation subset.

Validation global reconstruction mean squared error is used for checkpoint selection and early stopping. The model with the lowest validation reconstruction error is retained, with training stopped following 15 consecutive epochs without improvement. The resulting concept labelled latent representations are exported for subsequent supervised prediction.

\paragraph{Histopathology representation.}

Histopathology is incorporated through a separate encoding pathway because image derived features do not possess the molecular identifiers required for dictionary guided concept routing. As described in the previously developed imaging framework \cite{hussein2026vit}, histopathology features are obtained using a Vision Transformer based representation and compressed using a conventional autoencoder.

The present implementation uses the resulting precomputed patient level histopathology latent vectors, denoted by $\mathbf{z}_{i,\mathrm{IMG}}$. These representations are loaded as an additional modality for downstream subtype and survival prediction. Unlike the five molecular modalities, the image branch does not employ the twelve biological concept masks or generate concept labelled latent dimensions.

The representation learning stage therefore produces five molecular latent representations with predefined concept structure and one complementary histopathology representation. These six modality specific representations form the inputs to the supervised task heads described in Section~\ref{sec:taskheads}.

\paragraph{Dictionary and representation diagnostics.}

Figure~\ref{fig:ae_sanity} presents complementary diagnostics of the biological concept dictionary and Slot-AE reconstruction behaviour. Panel A illustrates the relative distribution of features assigned to the twelve predefined concepts within each molecular modality. Panel B quantifies the evenness of these assignments using normalised Shannon entropy, with annotations indicating the number of concepts receiving at least one feature.

Panel C presents reconstruction errors derived from the global decoder outputs. For each cancer, modality, and concept with assigned features, squared reconstruction errors on standardised molecular inputs are normalised by both the patient count and the number of features assigned to that concept. The resulting cohort level values are averaged across available cancer cohorts to obtain the displayed concept and modality summaries.

Concepts without assigned features are marked as not applicable (NA), rather than interpreted as having zero reconstruction error. The three panels therefore characterise dictionary coverage, assignment distribution and reconstruction behaviour. They serve as descriptive model diagnostics and do not independently establish biological correctness or causal interpretability.

\subsection{Modality Specific Task Heads and Evidence Objects}
\label{sec:taskheads}

\paragraph{Supervised prediction and validation.}

The latent representations generated in Section~\ref{sec:slotae} are used to train separate supervised task heads for cancer subtype classification and survival prognosis. For each cancer cohort, six modalities are considered: DNA methylation, SCNV, RNA-seq, miRNA, RPPA, and histopathology (IMG). Each modality is modelled independently, enabling its predictive performance and patient level evidence to be examined before multimodal fusion.

The latent representations are matched to clinical records using patient identifiers. Clinical subtype labels, overall survival times, and event indicators are used as supervision targets rather than predictive input features. Separate patient sets are constructed for the two prediction tasks according to the availability of the corresponding clinical outcomes and modality representations.

Fivefold stratified cross-validation is performed independently for each cancer cohort, modality, and prediction task. Stratification is based on subtype labels for classification and event status for survival modelling. Within each fold, latent representations are standardised using statistics derived exclusively from the training partition. The trained task heads are applied to the held out patients to generate predictions, confidence scores, and latent feature contributions. Outputs from the five folds are combined to construct patient level out-of-fold (OOF) evidence for subsequent multimodal fusion and conflict analysis. Predictive performance is evaluated using the aggregated OOF predictions.

\paragraph{Cancer subtype prediction.}

Cancer subtype classification is performed using multinomial logistic regression with L2 regularisation ($C=1.0$). Balanced class weights are applied to account for differences in subtype prevalence during model training. For lung adenocarcinoma, subtype categories containing fewer than 20 patients within the eligible modality specific cohort are grouped into a common \texttt{other} category before cross-validation to address the limited representation of rare subtypes.

For patient $i$ and modality $m$, the classifier produces a probability distribution over the available subtype classes:

\begin{equation}
\mathbf{p}_{i,m}
=
\left[
p_{i,m,1},\ldots,p_{i,m,Q}
\right],
\qquad
\sum_{q=1}^{Q}p_{i,m,q}=1,
\label{eq:sub_prob}
\end{equation}

where $Q$ denotes the number of subtype classes considered for the corresponding classification task. The predicted subtype corresponds to the class with the highest estimated probability.

To quantify patient level predictive confidence, the entropy of the predicted probability distribution is calculated as

\begin{equation}
H(\mathbf{p}_{i,m})
=
-\sum_{q=1}^{Q}
p_{i,m,q}\log p_{i,m,q}.
\label{eq:sub_entropy}
\end{equation}

The entropy is subsequently normalised to derive a confidence score:

\begin{equation}
C^{\mathrm{sub}}_{i,m}
=
1-
\frac{H(\mathbf{p}_{i,m})}{\log Q},
\label{eq:sub_conf}
\end{equation}

where $C^{\mathrm{sub}}_{i,m}\in[0,1]$. Higher confidence values correspond to predictions concentrated around a single subtype, whereas lower values indicate greater uncertainty across the predicted classes. This measure captures the concentration of the predicted probability distribution rather than calibrated predictive certainty.

Subtype classification performance is evaluated using OOF accuracy, balanced accuracy, and macro F1-score. Macro F1-score is selected as the modality reliability measure for subsequent RCA fusion because it assigns equal importance to each subtype class, irrespective of its prevalence.

\paragraph{Survival prognosis.}

Survival prognosis is performed using an L2 penalised Cox proportional hazards model \cite{cox1972regression}, which accounts for censored observations while estimating the relationship between latent representations and survival outcomes. Regularisation is employed to improve model stability given the dimensionality of the latent representations.

Within each training fold, near-zero variance latent dimensions are filtered to improve numerical stability. Model fitting is performed with an initial penalisation strength of $0.5$, increased to $1.0$ or $2.0$ when necessary to achieve convergence.

The fitted Cox model estimates the patient specific survival function $\hat{S}_{i,m}(t)$. To establish a common scale for comparing and integrating survival predictions across modalities, survival risk is expressed as the probability of an event within a predefined time horizon:

\begin{equation}
R^{\mathrm{surv}}_{i,m}
=
1-\hat{S}_{i,m}(t_c^\star),
\qquad
t_c^\star
=
\min\left(
1095,\max_j T_{j,c}
\right),
\label{eq:surv_prob}
\end{equation}

where $T_{j,c}$ denotes the observed follow-up time of patient $j$ in cancer cohort $c$. A three-year prediction horizon (1,095 days) is adopted across all four cancer cohorts. The resulting survival risk estimates are bounded within $[0,1]$, providing a consistent prediction scale for multimodal fusion.

Patient level survival confidence is defined as

\begin{equation}
C^{\mathrm{surv}}_{i,m}
=
2\left|
R^{\mathrm{surv}}_{i,m}-0.5
\right|,
\label{eq:surv_conf}
\end{equation}

where higher confidence values correspond to event probabilities closer to either zero or one. This measure represents the decisiveness of the survival prediction rather than calibrated predictive uncertainty.

Survival discrimination is evaluated using Harrell's concordance index (C-index), calculated from the OOF partial hazard scores. The resulting C-index serves as the modality reliability measure for subsequent survival fusion.

\paragraph{Latent feature contributions.}

The linear structure of the supervised task heads enables direct estimation of patient specific latent feature contributions. These contributions provide an explanatory representation of unimodal predictions and support the subsequent analysis of biological concepts associated with cross modality disagreement.

For subtype classification, the contribution of latent feature $j$ to the predicted class is calculated as

\begin{equation}
a^{\mathrm{sub}}_{i,m,j}
=
\widetilde{z}_{i,m,j}
\beta^{(\hat{q}_{i,m})}_{m,j},
\label{eq:sub_attribution}
\end{equation}

where $\widetilde{z}_{i,m,j}$ represents the standardised latent feature value and $\beta^{(\hat{q}_{i,m})}_{m,j}$ denotes the logistic regression coefficient associated with the predicted subtype $\hat{q}_{i,m}$. The standardisation parameters and regression coefficients are obtained from the corresponding training fold.

Similarly, for survival prognosis, the contribution of each latent feature to the Cox linear predictor is calculated as

\begin{equation}
a^{\mathrm{surv}}_{i,m,j}
=
\widetilde{z}_{i,m,j}
\beta^{\mathrm{Cox}}_{m,j},
\label{eq:surv_attribution}
\end{equation}

where $\beta^{\mathrm{Cox}}_{m,j}$ denotes the corresponding Cox regression coefficient estimated from the training fold.

For both prediction tasks, latent feature contributions are ranked according to their absolute magnitude. The ten highest ranked features are retained together with their signed contribution values, providing a compact representation of the factors contributing most strongly to each unimodal prediction.

For molecular modalities, the concept guided latent structure preserves the association between latent features and their predefined biological concepts. This enables predictive contributions to be traced to their corresponding concept slots. Histopathology contributions are retained at the image representation level.

The resulting contributions describe associations within the learned predictive models rather than causal relationships between biological features and clinical outcomes.

\paragraph{Construction of evidence objects.}

The OOF predictions, confidence scores, and latent feature contributions are combined into structured evidence objects representing the predictive and explanatory information provided by each available modality.

For subtype classification, the evidence object is defined as

\begin{equation}
\mathcal{E}^{\mathrm{sub}}_{i,m}
=
\left(
\hat{q}_{i,m},
\mathbf{p}_{i,m},
C^{\mathrm{sub}}_{i,m},
\mathcal{A}^{\mathrm{sub}}_{i,m}
\right),
\label{eq:sub_evidence}
\end{equation}

where $\hat{q}_{i,m}$ denotes the predicted subtype, $\mathbf{p}_{i,m}$ is the corresponding probability distribution, and $\mathcal{A}^{\mathrm{sub}}_{i,m}$ contains the selected latent feature contributions.

For survival prognosis, the evidence object is defined as

\begin{equation}
\mathcal{E}^{\mathrm{surv}}_{i,m}
=
\left(
R^{\mathrm{surv}}_{i,m},
C^{\mathrm{surv}}_{i,m},
\mathcal{A}^{\mathrm{surv}}_{i,m}
\right),
\label{eq:surv_evidence}
\end{equation}

where $\mathcal{A}^{\mathrm{surv}}_{i,m}$ represents the selected survival related latent feature contributions.

Each evidence object retains the corresponding patient identifier and modality association. Organising predictions in this manner provides a common evidence structure across heterogeneous molecular and histopathology representations without requiring direct concatenation of their latent features.

The predictive components are subsequently integrated through the RCA fusion mechanism described in Section~\ref{sec:fusion}, while the explanatory components are preserved for conflict specific refinement and biological concept analysis. Modality reliability is estimated separately from the corresponding OOF performance summaries.

\subsection{Reliability, Confidence and Agreement Fusion}
\label{sec:fusion}

The proposed Reliability, Confidence and Agreement (RCA) fusion mechanism integrates evidence at the prediction level. Rather than concatenating latent representations or assigning equal importance to all modalities, RCA determines patient specific modality weights based on three complementary factors: the predictive reliability of each modality within the cancer cohort, its confidence for the individual patient, and its agreement with the combined multimodal evidence.

Fusion is performed independently for subtype classification and survival prognosis. For patient $i$ and prediction task $t$, let $\mathcal{M}_i^{(t)}$ denote the subset of modalities providing the corresponding predictive evidence. This accommodates for incomplete modality availability by operating on the union of available patient records rather than requiring complete overlap across all six modalities.

\paragraph{Modality reliability.}

The predictive reliability of a modality may vary across cancer cohorts and prediction tasks. To account for these differences, modality reliability is estimated from the OOF performance of the supervised task heads described in Section~\ref{sec:taskheads}.

For cancer cohort $c$ and modality $m$, the initial reliability scores are defined as

\begin{equation}
q_{c,m}^{\mathrm{sub}}
=
\max(\mathrm{MacroF1}_{c,m},\epsilon),
\qquad
q_{c,m}^{\mathrm{surv}}
=
\max(\mathrm{Cindex}_{c,m},\epsilon),
\label{eq:reliability_raw}
\end{equation}

where $\epsilon=10^{-6}$ prevents zero reliability weights. The reliability scores are subsequently normalised across modalities:

\begin{equation}
\rho_{c,m}^{(t)}
=
\frac{q_{c,m}^{(t)}}
{\sum_{\ell\in\mathcal{M}}q_{c,\ell}^{(t)}},
\label{eq:reliability_norm}
\end{equation}

where $\mathcal{M}$ represents the complete set of six modalities and $t\in\{\mathrm{sub},\mathrm{surv}\}$.

The resulting reliability scores provide cancer and task specific weighting priors that reflect the relative predictive performance of the individual modalities.

\paragraph{Patient level confidence.}

Although modality reliability reflects overall predictive performance within a cohort, it does not account for variations in prediction confidence between individual patients. RCA therefore incorporates the patient specific confidence scores defined in Equations~\eqref{eq:sub_conf} and~\eqref{eq:surv_conf}.

Confidence is transformed according to

\begin{equation}
\gamma(C_{i,m}^{(t)})
=
0.5+0.5C_{i,m}^{(t)}.
\label{eq:confidence}
\end{equation}

The transformation restricts the confidence factor to $[0.5,1]$, allowing more confident predictions to receive greater relative influence while preventing low confidence alone from completely suppressing a modality.

\paragraph{Preliminary consensus estimation.}

Before assessing cross modality agreement, a preliminary consensus is constructed by combining modality reliability and patient level confidence. The initial weight assigned to each available modality is defined as

\begin{equation}
\widetilde{w}_{i,m}^{(t)}
=
\frac{
\rho_{c,m}^{(t)}
\gamma(C_{i,m}^{(t)})
}{
\sum_{\ell\in\mathcal{M}_i^{(t)}}
\rho_{c,\ell}^{(t)}
\gamma(C_{i,\ell}^{(t)})
}.
\label{eq:base_weights}
\end{equation}

For subtype classification, modality probability vectors are aligned to a common cohort level class space before aggregation. The preliminary subtype and survival consensus predictions are respectively calculated as

\begin{equation}
\begin{aligned}
\mathbf{p}_{i}^{\mathrm{cons}}
&=
\sum_{m\in\mathcal{M}_i^{(\mathrm{sub})}}
\widetilde{w}_{i,m}^{(\mathrm{sub})}
\mathbf{p}_{i,m},
\\
R_{i}^{\mathrm{cons}}
&=
\sum_{m\in\mathcal{M}_i^{(\mathrm{surv})}}
\widetilde{w}_{i,m}^{(\mathrm{surv})}
R_{i,m}^{\mathrm{surv}}.
\end{aligned}
\label{eq:consensus}
\end{equation}

These preliminary consensus predictions establish patient specific reference points against which individual modality predictions can be compared.

\paragraph{Cross modality agreement.}

Reliability and confidence alone do not capture contradictory predictions across modalities. To address this limitation, RCA quantifies the deviation of each modality from the preliminary consensus using task specific disagreement measures.

For subtype classification, disagreement is measured using Jensen--Shannon divergence \cite{lin1991divergence}:

\begin{equation}
d_{i,m}^{\mathrm{sub}}
=
\mathrm{JS}
\left(
\mathbf{p}_{i,m},
\mathbf{p}_{i}^{\mathrm{cons}}
\right),
\label{eq:sub_disagreement}
\end{equation}

where Jensen--Shannon divergence between probability distributions $\mathbf{p}$ and $\mathbf{q}$ is defined as

\begin{equation}
\mathrm{JS}(\mathbf{p},\mathbf{q})
=
\frac{1}{2}
D_{\mathrm{KL}}(\mathbf{p}\|\mathbf{u})
+
\frac{1}{2}
D_{\mathrm{KL}}(\mathbf{q}\|\mathbf{u}),
\end{equation}

with $\mathbf{u}=(\mathbf{p}+\mathbf{q})/2$, where $D_{\mathrm{KL}}$ denotes the Kullback--Leibler divergence.

For survival prognosis, disagreement is quantified as the absolute deviation between the modality specific event probability and the preliminary consensus risk:

\begin{equation}
d_{i,m}^{\mathrm{surv}}
=
\left|
R_{i,m}^{\mathrm{surv}}
-
R_{i}^{\mathrm{cons}}
\right|.
\label{eq:surv_disagreement}
\end{equation}

The corresponding agreement factor is defined using an exponential transformation:

\begin{equation}
A_{i,m}^{(t)}
=
\exp\left(-\alpha_t d_{i,m}^{(t)}\right),
\label{eq:agreement}
\end{equation}

where $\alpha_{\mathrm{sub}}=6$ and $\alpha_{\mathrm{surv}}=8$ are fixed task specific coefficients controlling the sensitivity of modality weighting to disagreement.

The exponential transformation assigns progressively lower weights to predictions that deviate from the consensus, allowing contradictory evidence to retain a reduced contribution rather than being excluded entirely.

\paragraph{Adaptive RCA weighting and prediction.}

The final modality weights integrate reliability, confidence, and agreement through a multiplicative formulation:

\begin{equation}
w_{i,m}^{(t)}
=
\frac{
\rho_{c,m}^{(t)}
\gamma(C_{i,m}^{(t)})
A_{i,m}^{(t)}
}{
\sum_{\ell\in\mathcal{M}_i^{(t)}}
\rho_{c,\ell}^{(t)}
\gamma(C_{i,\ell}^{(t)})
A_{i,\ell}^{(t)}
}.
\label{eq:rca_weights}
\end{equation}

The resulting weights are normalised across the available modalities, satisfying

\begin{equation}
\sum_{m\in\mathcal{M}_i^{(t)}}
w_{i,m}^{(t)}=1.
\end{equation}

The final fused subtype probability distribution is obtained as

\begin{equation}
\mathbf{p}_{i}^{\mathrm{RCA}}
=
\sum_{m\in\mathcal{M}_i^{(\mathrm{sub})}}
w_{i,m}^{(\mathrm{sub})}
\mathbf{p}_{i,m},
\label{eq:sub_fuse}
\end{equation}

with the predicted subtype determined by the class with the highest fused probability.

Similarly, the final fused survival risk is calculated as

\begin{equation}
R_{i}^{\mathrm{RCA}}
=
\sum_{m\in\mathcal{M}_i^{(\mathrm{surv})}}
w_{i,m}^{(\mathrm{surv})}
R_{i,m}^{\mathrm{surv}}.
\label{eq:surv_fuse}
\end{equation}

When only one modality is available, its normalised weight equals one, preserving the original unimodal prediction. Missing modalities do not contribute to the fused output.

This method, therefore combines cohort level predictive reliability with patient level confidence and cross modality agreement, producing adaptive predictions without modifying the underlying unimodal models. Importantly, reducing the influence of disagreeing modalities does not establish that their predictions are incorrect. The original modality predictions, disagreement scores, and explanatory contributions are retained for subsequent conflict detection, weight refinement, and biological concept analysis.

\subsection{Patient Level Conflict Detection}
\label{sec:conflict}

Although RCA incorporates cross modality agreement into fusion, the resulting predictions may still conceal substantial differences between individual modality estimates. We therefore quantify patient level disagreement independently of the final fused prediction to identify cases in which the available modalities provide conflicting evidence.

For patient $i$ and prediction task $t\in\{\mathrm{sub},\mathrm{surv}\}$, the overall disagreement score is calculated by averaging the modality specific deviations defined in Section~\ref{sec:fusion}:

\begin{equation}
\bar{d}_{i}^{(t)}
=
\frac{1}{|\mathcal{M}_i^{(t)}|}
\sum_{m\in\mathcal{M}_i^{(t)}}
d_{i,m}^{(t)},
\label{eq:conflict}
\end{equation}

where $\mathcal{M}_i^{(t)}$ denotes the modalities available for the corresponding patient and task. Subtype disagreement is measured using the mean Jensen--Shannon divergence between modality probability distributions and the preliminary RCA consensus, while survival disagreement is measured using the mean absolute deviation of modality risk estimates from the corresponding consensus.

Because disagreement magnitudes vary between cancer cohorts and prediction tasks, conflict cases are identified using cohort and task specific thresholds. For each cancer cohort $c$, the threshold $\tau_c^{(t)}$ is defined as the 90th percentile of valid patient disagreement scores. A patient is classified as a conflict case when

\begin{equation}
\mathrm{Conflict}_{i}^{(t)}
=
\mathbb{I}
\left[
\bar{d}_{i}^{(t)}
\geq \tau_c^{(t)}
\right],
\label{eq:conflict_flag}
\end{equation}

where $\mathbb{I}[\cdot]$ is the indicator function.

This procedure identifies patients with the highest relative disagreement within each cancer cohort and prediction task, without imposing a common numerical threshold across subtype and survival predictions. Patients with only one available modality have zero within-patient disagreement and retain their unimodal prediction.

Conflict status is established from the original modality evidence before any subsequent weight refinement. The identified groups are retained for both conflict specific refinement and biological concept analysis, allowing disagreement to be investigated independently of post hoc adjustments to fusion weights.

\subsection{Conflict Specific Weight Refinement}
\label{sec:reasoning}

To investigate whether substantial persistent disagreement for individual patients can be reduced, we introduce a conflict specific weight refinement procedure that operates exclusively on the high-conflict patients identified in Section~\ref{sec:conflict}. The procedure adjusts the existing RCA weights without modifying unimodal predictions or retraining the underlying models. Patients outside the conflict subset retain their original RCA predictions and weights.

\paragraph{Iterative disagreement assessment.}

Refinement begins with the modality weights produced by RCA and proceeds for a maximum of two iterations. At each iteration $r$, the current fused prediction is recomputed from the available unimodal evidence using the updated weights.

For subtype classification, the disagreement of modality $m$ is measured using Jensen--Shannon divergence between its probability distribution and the current fused distribution. For survival prognosis, disagreement is measured as the absolute deviation from the current fused event probability:

\begin{equation}
d_{i,m}^{(r,t)}
=
\begin{cases}
\mathrm{JS}\left(
\mathbf{p}_{i,m},
\mathbf{p}_{i}^{(r)}
\right),
& t=\mathrm{sub},\\[2mm]
\left|
R_{i,m}^{\mathrm{surv}}-R_i^{(r)}
\right|,
& t=\mathrm{surv},
\end{cases}
\label{eq:refine_disagreement}
\end{equation}

where $\mathbf{p}_{i}^{(r)}$ and $R_i^{(r)}$ represent the current fused subtype distribution and survival risk, respectively. The mean disagreement is defined as

\begin{equation}
D_i^{(r,t)}
=
\frac{1}{|\mathcal{M}_i^{(t)}|}
\sum_{m\in\mathcal{M}_i^{(t)}}
d_{i,m}^{(r,t)}.
\label{eq:refine_mean_disagreement}
\end{equation}

Unlike the initial conflict scores used for patient selection, these deviations are recalculated against the current fused prediction at each refinement iteration.

\paragraph{Deterministic and LLM-guided outlier identification.}

Two refinement variants are considered. The deterministic variant identifies the modality with the greatest deviation from the current fused prediction and assigns it a downweight factor of $0.5$.

The LLM-guided variant uses \texttt{gpt-4o-mini} with temperature set to zero to assess potential outlier modalities. For each selected patient, the model receives a structured evidence packet containing the prediction task, available modalities, current consensus prediction, mean disagreement, and modality specific predictions, confidence scores, and deviations from the consensus. Up to six leading latent feature contributions per modality are included as additional explanatory context.

The model is instructed to identify only modalities that are inconsistent with the consensus and exhibit low confidence. The central prompt instruction is:

\begin{quote}
\small
You are resolving cross-modality conflict. Select ONLY modality outliers: those inconsistent with the consensus AND low confidence. Return STRICT JSON ONLY. Downweight factors must be in [0.2, 0.8] and only for the listed outliers. DO NOT boost any modality.
\end{quote}

The requested JSON response contains three fields: \texttt{outliers}, identifying the selected modalities; \texttt{downweight}, specifying their proposed adjustment factors; and \texttt{reasons}, providing brief explanations for the decisions.

Returned modality identifiers are checked against the available inputs, and adjustment factors are constrained to the permitted interval $[0.2,0.8]$. If a valid response cannot be obtained after repeated attempts, a deterministic fallback selects the modality with the greatest disagreement and assigns a factor of $0.5$. The LLM therefore proposes bounded weight adjustments rather than directly generating or replacing patient predictions.

\paragraph{Bounded weight adjustment.}

For each available modality, a candidate weight is calculated by applying an additional disagreement penalty and the selected adjustment factor to its current weight:

\begin{equation}
\widetilde{w}_{i,m}^{(r+1,t)}
=
w_{i,m}^{(r,t)}
\exp\left(
-\alpha_t d_{i,m}^{(r,t)}
\right)
\delta_{i,m}^{(r,t)},
\label{eq:refine_weight}
\end{equation}

where $\alpha_{\mathrm{sub}}=6$ and $\alpha_{\mathrm{surv}}=8$, consistent with the task specific agreement coefficients used in RCA.

For the LLM-guided variant, $\delta_{i,m}^{(r,t)}\in[0.2,0.8]$ for selected outliers and equals one for all remaining modalities. In the deterministic variant, the modality with the greatest disagreement receives $\delta_{i,m}^{(r,t)}=0.5$, while all other modalities retain a factor of one.

Candidate weights are subsequently normalised across the available modalities:

\begin{equation}
w_{i,m}^{\mathrm{cand},(r+1,t)}
=
\frac{
\widetilde{w}_{i,m}^{(r+1,t)}
}{
\displaystyle
\sum_{\ell\in\mathcal{M}_i^{(t)}}
\widetilde{w}_{i,\ell}^{(r+1,t)}
}.
\label{eq:refine_normalisation}
\end{equation}

This formulation preserves the nonnegative, unit-sum weighting structure of RCA. Although the adjustment factors do not directly amplify any modality, normalisation can increase the relative weight of modalities that receive smaller penalties.

\paragraph{Update acceptance and stability constraints.}

A candidate update is evaluated by recomputing the fused prediction and its associated mean disagreement. The update is accepted only when

\begin{equation}
D_i^{\mathrm{cand},(r+1,t)}
\leq
D_i^{(r,t)}+\epsilon_d,
\label{eq:refine_accept}
\end{equation}

where $\epsilon_d=10^{-12}$ provides numerical tolerance.

For subtype classification, an additional entropy constraint is imposed:

\begin{equation}
H\left(
\mathbf{p}_i^{\mathrm{cand},(r+1)}
\right)
\geq
H\left(
\mathbf{p}_i^{(r)}
\right)-\epsilon_H,
\label{eq:refine_entropy_guard}
\end{equation}

with $\epsilon_H=10^{-6}$. This prevents candidate updates that substantially reduce the entropy of the fused subtype distribution, limiting excessive concentration of predicted probabilities during refinement.

If the applicable conditions are satisfied, the candidate weights are retained for the next iteration. Otherwise, the preceding weights are restored. The procedure therefore constrains changes in prediction-level consistency, without assuming that reduced disagreement necessarily improves clinical predictive accuracy.

\paragraph{Refinement outputs and auditability.}

Following the refinement iterations, the final subtype probability distribution and survival risk are recomputed using the accepted modality weights. The procedure retains the original unimodal predictions and records the selected outliers, adjustment factors, decision explanations, disagreement values, and update acceptance status.

The deterministic and LLM-guided variants are evaluated separately to distinguish the effects of the underlying disagreement penalty from the additional LLM-proposed adjustments. This refinement stage provides an auditable mechanism for investigating conflicting predictive evidence, while the original conflict assignments are preserved for biological concept enrichment analysis described in Section~\ref{sec:conflict_enrichment}.

\subsection{Conflict-Driven Biological Concept Enrichment}
\label{sec:conflict_enrichment}

Cross modality disagreement may be associated with differences in the biological concepts contributing to individual predictions. We examine these associations by comparing biological concept contributions between conflict and non-conflict patients across the four cancer cohorts, separately for subtype classification and survival prognosis. The analysis uses the original conflict groups identified in Section~\ref{sec:conflict}, before any weight refinement, to preserve the relationship between biological evidence and the initial predictive disagreement.

\paragraph{Patient level concept contributions.}

The concept guided autoencoders described in Section~\ref{sec:slotae} organise molecular latent features into twelve predefined biological concepts. This structure allows the contributions of latent features to the supervised predictions to be traced back to their associated concepts.

For each patient and available molecular modality, the ten most influential latent features are identified using their absolute contribution magnitudes, as described in Section~\ref{sec:taskheads}. These contributions are grouped according to their biological concept assignments and combined to calculate a patient level score for each concept:

\begin{equation}
S_{i,c}^{(t)}
=
\sum_{m\in\mathcal{M}_{i,\mathrm{mol}}^{(t)}}
\sum_{k=1}^{10}
\mathbb{I}
\left[
\phi(f_{i,m,k}^{(t)})=c
\right]
\left|a_{i,m,k}^{(t)}\right|,
\label{eq:concept_score}
\end{equation}

where $S_{i,c}^{(t)}$ represents the contribution score of concept $c$ for patient $i$ and task $t$. The function $\phi(\cdot)$ identifies the biological concept associated with latent feature $f_{i,m,k}^{(t)}$, while $a_{i,m,k}^{(t)}$ denotes its signed contribution. The indicator function includes only features assigned to the corresponding concept.

The resulting score summarises the magnitude of the retained predictive contributions associated with each biological concept across the available molecular modalities. Histopathology features are excluded because their latent representations do not have predefined molecular concept assignments. A zero score indicates that no nonzero contribution from the concept was retained among the selected features.

\paragraph{Comparison between conflict and non-conflict patients.}

For each cancer cohort and prediction task, patients are divided into conflict and non-conflict groups using the classifications established in Section~\ref{sec:conflict}. The distributions of their concept contribution scores are compared using a two-sided Mann--Whitney U test~\cite{mann1947test}.

The relative difference in mean contribution between the two groups is measured using log fold-change:

\begin{equation}
\log_2\mathrm{FC}_{c}^{(t)}
=
\log_2
\left(
\frac{
\mu_{c,\mathrm{conf}}^{(t)}+\epsilon
}{
\mu_{c,\mathrm{nonconf}}^{(t)}+\epsilon
}
\right),
\label{eq:concept_logfc}
\end{equation}

where $\mu_{c,\mathrm{conf}}^{(t)}$ and $\mu_{c,\mathrm{nonconf}}^{(t)}$ represent the mean contribution scores of concept $c$ in the conflict and non-conflict groups, respectively. A small constant $\epsilon=10^{-12}$ is included to avoid division by zero.

A positive log fold-change indicates a higher mean concept contribution among conflict patients, while a negative value indicates a higher contribution among non-conflict patients. Statistical significance is assessed using the Benjamini--Hochberg procedure~\cite{benjamini1995controlling}, which controls the false discovery rate across the twelve concepts within each cancer cohort and prediction task.

\paragraph{Biological interpretation.}

This analysis identifies biological concepts whose predictive contributions differ significantly between conflict and non-conflict patients. The findings help characterise the biological information associated with cross modality disagreement and provide an interpretable connection between the learned molecular representations and patient level predictions.

Importantly, these associations reflect contributions within the predictive models. They do not establish causal relationships or provide independent experimental validation of the identified biological processes.

\section{Experiments and Results}
\label{sec:experiments}

\subsection{Datasets}
\label{sec:datasets}

The proposed framework is evaluated using four TCGA-derived cancer cohorts: breast cancer (BREAST), glioma (GLIOMA), kidney cancer (KIDNEY), and lung adenocarcinoma (LUAD). Molecular and clinical data were obtained from LinkedOmics~\cite{vasaikar2018linkedomics}, while histopathology whole-slide images were obtained from the TCGA data portal~\cite{tcga2013pancancer}. Histopathology representations were extracted using the pretrained Vision Transformer framework described in~\cite{hussein2026vit}.

Each cohort includes five molecular modalities: somatic copy number variation (SCNV), RNA sequencing (RNA), DNA methylation (METH), microRNA expression (miRNA), and reverse phase protein arrays (RPPA), together with histopathology representations (IMG). Table~\ref{tab:dataset_summary} summarises the cohort characteristics and original input feature dimensions.

\begin{table}[t]
\centering
\small
\setlength{\tabcolsep}{5pt}
\renewcommand{\arraystretch}{1.2}
\caption{Dataset characteristics and input feature dimensions across the four cancer cohorts.}
\label{tab:dataset_summary}
\begin{tabular*}{\linewidth}{@{\extracolsep{\fill}}lrrrrrrr@{}}
\hline
Cancer & Patients & SCNV & RNA & METH & miRNA & RPPA & IMG \\
\hline
BREAST & 1,093 & 24,777 & 20,156 & 20,107 & 824 & 176 & 1,024 \\
GLIOMA & 1,090 & 24,777 & 20,119 & 20,115 & 792 & 145 & 1,024 \\
KIDNEY & 889 & 24,777 & 20,191 & 20,117 & 800 & 203 & 1,024 \\
LUAD   & 516 & 24,777 & 19,989 & 20,116 & 810 & 175 & 1,024 \\
\hline
\end{tabular*}
\end{table}

The number of eligible patients differs between modalities and prediction tasks because molecular measurements, histopathology representations, subtype annotations, and survival outcomes are not uniformly available. Accordingly, subtype classification and survival prognosis are evaluated using their respective eligible patient populations, while RCA fusion accommodates patients with incomplete modality coverage.

\subsection{Unimodal Predictive Performance}
\label{sec:unimodal}

\begin{figure}
\centering
\includegraphics[width=\linewidth]{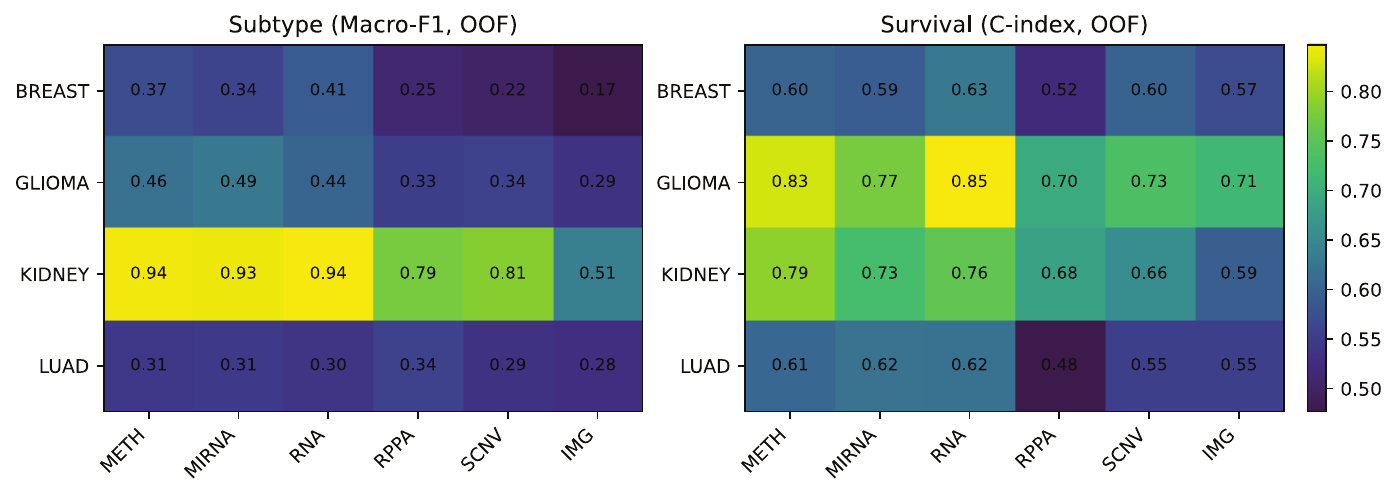}
\caption{Out-of-fold unimodal predictive performance across four cancer cohorts and six modalities. (A) Macro F1-score for subtype classification. (B) C-index for survival prognosis. Higher values indicate better predictive performance.}
\label{fig:unimodal_perf}
\end{figure}

We first evaluate the independently trained modality specific task heads as unimodal predictive baselines. Performance is assessed using aggregated out-of-fold (OOF) predictions, with macro F1-score for cancer subtype classification and Harrell's concordance index (C-index) for survival prognosis. Figure~\ref{fig:unimodal_perf} presents the results across the four cancer cohorts and six modalities.

Subtype classification performance varies substantially across cancer cohorts. KIDNEY exhibits the highest overall performance, with macro F1-scores ranging from 0.505 for histopathology to 0.945 for RNA. RNA also achieves the strongest subtype performance in BREAST (0.408), while miRNA achieves the highest score in GLIOMA (0.488) and RPPA in LUAD (0.335). In contrast to KIDNEY, subtype classification remains more challenging in BREAST, GLIOMA, and LUAD, with generally lower macro F1-scores across modalities.

Survival prognosis exhibits a different performance pattern. GLIOMA achieves the strongest survival discrimination, with RNA and methylation obtaining C-indices of 0.847 and 0.827, respectively. The highest unimodal C-indices in the remaining cohorts are 0.790 for methylation in KIDNEY, 0.629 for RNA in BREAST, and 0.621 for miRNA in LUAD. These results demonstrate that modality effectiveness varies according to both cancer type and prediction task.

The variation in predictive performance also reflects differences in patient availability and subtype composition across modality specific datasets. In particular, some modality and cohort combinations contain fewer represented subtype classes, making direct comparisons of classification scores descriptive rather than strictly matched evaluations.

Overall, the unimodal results demonstrate that no single modality consistently provides the strongest predictive performance across all cohorts and tasks. They establish the individual predictive evidence used by RCA fusion and provide a reference for assessing multimodal integration. However, the principal objective of the subsequent analysis extends beyond predictive performance to the identification and interpretation of disagreement between modality specific predictions.

\subsection{RCA Fusion Performance and Modality Contributions}
\label{sec:results_fusion_analysis}

\begin{figure*}
\centering
\includegraphics[width=\textwidth]{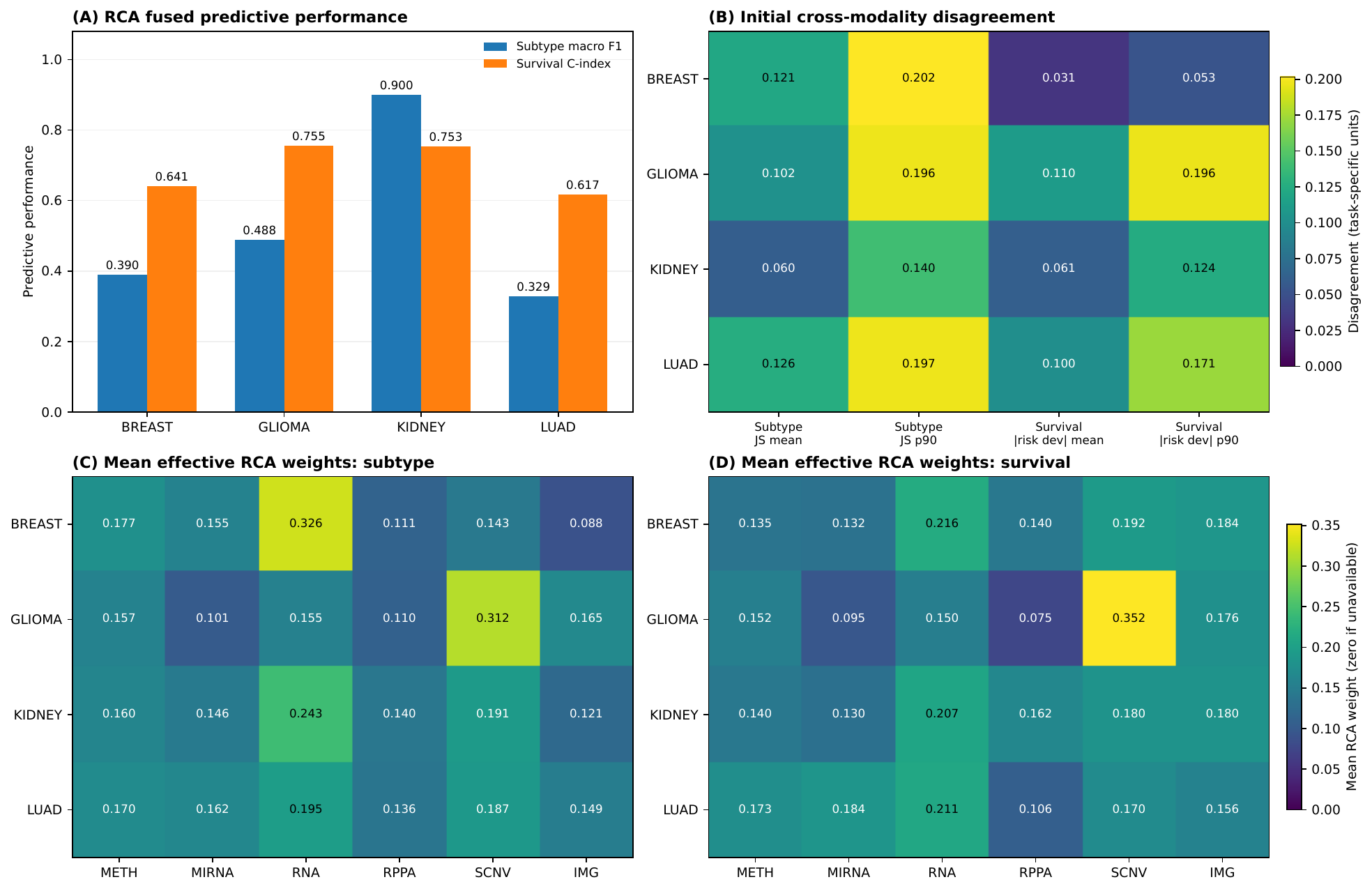}
\caption{RCA fusion performance and modality contributions across four cancer cohorts. (A) Fused subtype macro F1-score and survival C-index. (B) Mean and 90th-percentile patient disagreement for subtype and survival prediction. (C--D) Mean effective RCA modality weights for subtype classification and survival prognosis, respectively. Missing modalities contribute zero to the cohort-level mean weights.}
\label{fig:fusion4panel}
\end{figure*}

The Reliability, Confidence and Agreement (RCA) fusion framework integrates unimodal predictions using adaptive weights that account for predictive reliability, patient level confidence, and cross modality agreement, as described in Section~\ref{sec:fusion}. We evaluate the resulting subtype and survival predictions across the four cancer cohorts and examine how modality contributions vary between cancer types and prediction tasks. Figure~\ref{fig:fusion4panel} summarises the fused predictive performance, disagreement statistics, and modality weighting patterns.

\paragraph{Fused predictive performance.}

Figure~\ref{fig:fusion4panel}A presents the predictive performance of RCA fusion using out-of-fold unimodal evidence. Subtype classification shows substantial variation across cohorts, with the highest macro F1-score achieved in KIDNEY (0.900), followed by GLIOMA (0.488), BREAST (0.390), and LUAD (0.329). Survival prognosis exhibits a different pattern, with the highest C-index observed in GLIOMA (0.755), followed by KIDNEY (0.753), BREAST (0.641), and LUAD (0.617).

These findings demonstrate that RCA can integrate heterogeneous modality predictions across different cancer cohorts, although the resulting predictive performance remains dependent on the cohort and task. Compared with the unimodal baselines in Section~\ref{sec:unimodal}, fusion does not consistently outperform the strongest individual modality. This is consistent with the broader objective of the framework, which prioritises the integration and interpretation of potentially conflicting evidence rather than predictive accuracy alone.

\paragraph{Adaptive modality contributions.}

Figures~\ref{fig:fusion4panel}C and~\ref{fig:fusion4panel}D present the mean effective RCA weights for subtype classification and survival prognosis, respectively. The weights are averaged across the patient union within each cohort and task, with unavailable modalities contributing zero. Consequently, these averages reflect both modality availability and the relative influence assigned by RCA.

For subtype classification, RNA receives the highest mean weight in BREAST (0.326), KIDNEY (0.243), and LUAD (0.195). In contrast, SCNV contributes most strongly in GLIOMA (0.312), exceeding the contributions of the other modalities. Histopathology receives smaller but nonzero mean weights across all cohorts, ranging from 0.088 in BREAST to 0.165 in GLIOMA.

Survival prediction exhibits a similar but distinct weighting pattern. RNA receives the highest mean weight in BREAST (0.216), KIDNEY (0.207), and LUAD (0.211), whereas SCNV dominates in GLIOMA (0.352). The contributions of methylation, miRNA, RPPA, and histopathology also vary across cohorts, indicating that the relative influence of individual modalities depends on the prediction task and the available patient evidence.

The results show that RCA does not rely on a fixed weighting strategy across cancer cohorts. Instead, it adjusts modality contributions according to predictive reliability, confidence, and agreement while accommodating incomplete modality availability. The disagreement patterns associated with these predictions, including the identification of high-conflict patients, are examined separately in Section~\ref{sec:results_disagreement}.

\subsection{Patient-Level Disagreement and Conflict Profiles}
\label{sec:results_disagreement}

Beyond fused predictive performance, we examine the extent of disagreement between modality specific predictions across the four cancer cohorts. Disagreement is calculated from the original unimodal evidence before weight refinement, using the patient level conflict measure defined in Section~\ref{sec:conflict}. Figure~\ref{fig:fusion4panel}B presents the mean disagreement and its 90th percentile for subtype classification and survival prognosis.

\paragraph{Subtype disagreement.}

Subtype disagreement varies across cancer cohorts, with the highest mean Jensen--Shannon divergence observed in LUAD (0.126), followed by BREAST (0.121), GLIOMA (0.102), and KIDNEY (0.060). The corresponding 90th-percentile values are 0.197, 0.202, 0.196, and 0.140, respectively.

Although KIDNEY exhibits the lowest overall subtype disagreement, BREAST and LUAD show greater variation between modality predictions. Notably, BREAST has the highest 90th-percentile disagreement (0.202), despite LUAD having the highest cohort mean. These findings indicate that both the average disagreement and its upper range vary between cancer cohorts.

\paragraph{Survival disagreement.}

Survival prognosis reveals a different pattern. GLIOMA exhibits the highest mean absolute risk deviation (0.110), followed by LUAD (0.100), KIDNEY (0.061), and BREAST (0.031). The corresponding 90th-percentile values are 0.196, 0.171, 0.124, and 0.053, respectively.

These results indicate greater variation in modality specific survival risk estimates for GLIOMA and LUAD, whereas BREAST exhibits comparatively consistent survival predictions. Because subtype disagreement is measured using Jensen--Shannon divergence and survival disagreement using absolute risk deviation, their numerical magnitudes are interpreted separately rather than directly compared across tasks.

\paragraph{High-conflict patient identification.}

Using the cohort and task specific 90th-percentile thresholds, patients exhibiting the highest disagreement are designated as conflict cases. This procedure identifies 110, 111, 94, and 53 patients for subtype classification in BREAST, GLIOMA, KIDNEY, and LUAD, respectively. For survival prognosis, the corresponding conflict subsets contain 106, 105, 91, and 50 patients.

The conflict subsets represent approximately 10\% of patients with available predictive evidence within each cohort and task. This proportion follows from the percentile-based selection criterion and should not be interpreted as the natural prevalence of biological disagreement.

Overall, the results demonstrate that cross modality predictive disagreement is heterogeneous across cancer cohorts and clinical prediction tasks. Importantly, disagreement does not necessarily indicate an incorrect prediction or a biological abnormality. Instead, the identified conflict cases provide a defined patient population for evaluating constrained weight refinement and examining associations between predictive disagreement and biological concept contributions in the subsequent analyses.

\subsection{Conflict-Specific Weight Refinement}
\label{sec:conflict_results}

The effect of conflict specific weight refinement is evaluated on the high-conflict patient subsets identified in Section~\ref{sec:results_disagreement}. Both deterministic and LLM-guided refinement are compared with the original RCA predictions. The analysis examines changes in predictive performance and patient level disagreement, recognising that greater agreement between modalities does not necessarily imply improved clinical prediction.

\paragraph{Predictive performance.}

Table~\ref{tab:refinement_performance} reports subtype macro F1-score and survival C-index before and after refinement. Subtype classification performance remains unchanged across all four cancer cohorts. Survival discrimination exhibits small and mixed changes, with marginal improvements in BREAST (0.6413 to 0.6414), KIDNEY (0.7531 to 0.7540), and LUAD (0.6171 to 0.6190), but a decline in GLIOMA (0.7546 to 0.7489).

These results indicate that the refinement procedure does not consistently improve predictive performance. Its contribution is therefore examined primarily through its ability to adjust conflicting modality evidence under the constraints described in Section~\ref{sec:reasoning}.

\begin{table}[t]
\centering
\small
\setlength{\tabcolsep}{5pt}
\renewcommand{\arraystretch}{1.15}
\caption{Predictive performance before and after conflict specific refinement. Deterministic and LLM-guided refinement produced identical aggregate performance results.}
\label{tab:refinement_performance}
\begin{tabular}{lcccc}
\hline
& \multicolumn{2}{c}{Subtype macro F1}
& \multicolumn{2}{c}{Survival C-index} \\
Cancer & RCA & Refined & RCA & Refined \\
\hline
BREAST & 0.3897 & 0.3897 & 0.6413 & 0.6414 \\
GLIOMA & 0.4878 & 0.4878 & 0.7546 & 0.7489 \\
KIDNEY & 0.9000 & 0.9000 & 0.7531 & 0.7540 \\
LUAD   & 0.3291 & 0.3291 & 0.6171 & 0.6190 \\
\hline
\end{tabular}
\end{table}

\paragraph{Patient level disagreement.}

The refinement procedure exhibits markedly different behaviour between subtype classification and survival prognosis. Among the 368 high-conflict subtype patients, only one patient receives an accepted weight adjustment, leaving the original RCA weights unchanged for nearly all cases. Consequently, subtype disagreement remains largely unchanged, consistent with the absence of changes in macro F1-score.

\begin{figure}
\centering
\includegraphics[width=0.75\linewidth]{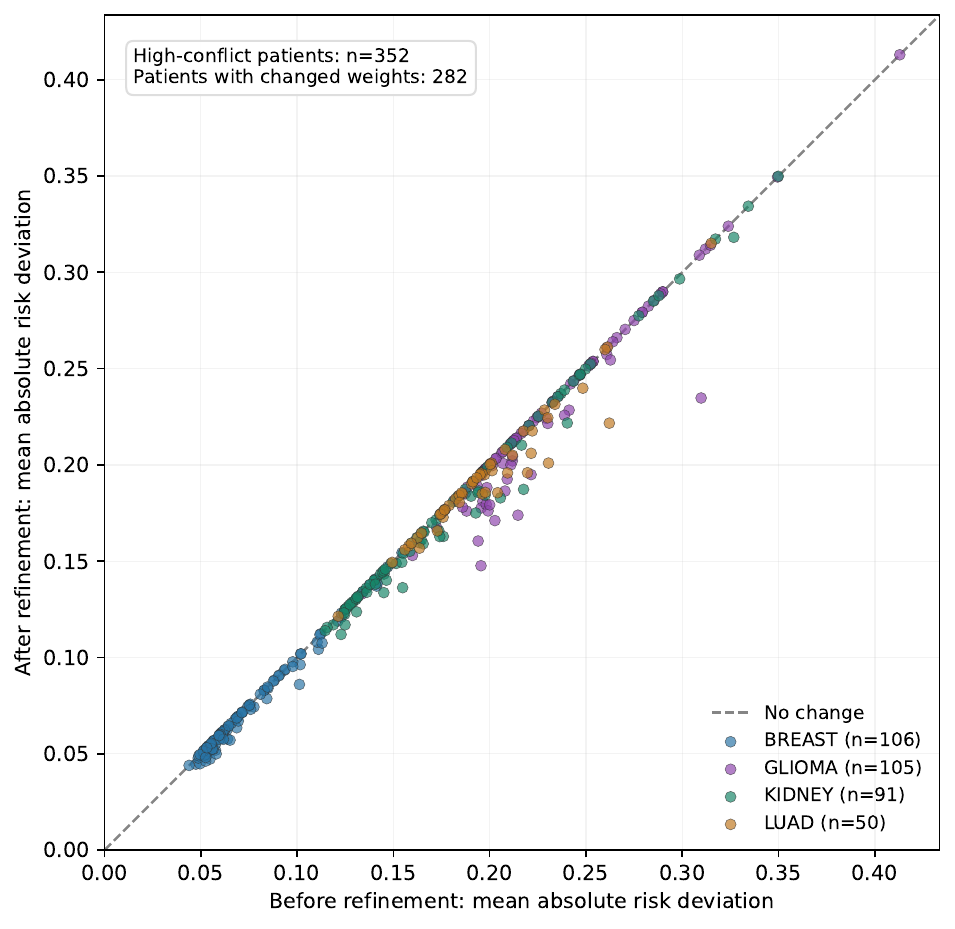}
\caption{Patient level survival disagreement before and after conflict specific weight refinement. Each point represents a patient from the original high-conflict subset, coloured by cancer cohort. Disagreement is measured as the mean absolute deviation between unimodal survival risks and the corresponding fused prediction. The dashed diagonal indicates no change, while points below it indicate reduced disagreement.}
\label{fig:refinement_survival}
\end{figure}

For survival prognosis, refinement modifies the fusion weights of 282 out of 352 high-conflict patients across the four cohorts. Figure~\ref{fig:refinement_survival} compares the disagreement of individual patients before and after refinement. For this comparison, disagreement is calculated against the corresponding fused prediction at both stages, ensuring a consistent measure.

Many patients exhibit modest reductions in disagreement, with their observations falling below the diagonal reference line. Other patients remain close to the diagonal, indicating little or no change. These patterns suggest that constrained weight adjustment can reduce disagreement for selected patients, although the magnitude of improvement varies considerably.

\paragraph{Deterministic and LLM-guided refinement.}

The deterministic and LLM-guided refinement variants yield identical aggregate predictive performance, disagreement summaries, and accepted-update counts across all four cancer cohorts. The matched patient level analysis also shows equivalent disagreement values for both variants. These results provide no evidence of an additional benefit from LLM-guided adjustment over the deterministic approach in the current experiments. As the implementation includes a deterministic fallback for unsuccessful LLM responses, the contribution of LLM-generated decisions cannot be established from these results alone.

Refinement exhibits distinct behaviour across prediction tasks. For subtype classification, only one of 368 high-conflict patients receives an accepted weight adjustment, leaving the original RCA predictions largely unchanged. In contrast, survival refinement modifies the fusion weights of 282 out of 352 high-conflict patients, producing modest reductions in disagreement for a subset of cases.

These reductions reflect smaller deviations between the original unimodal predictions and the adjusted fused consensus, rather than changes to the unimodal predictions themselves. Moreover, improved agreement does not necessarily translate into better predictive performance, as demonstrated by the mixed changes in survival C-index.

Overall, conflict specific refinement provides a constrained mechanism for managing the influence of disagreeing modalities without retraining the underlying models. The findings highlight the task dependent behaviour of refinement and reinforce the distinction between predictive accuracy and the management of conflicting evidence.

\subsection{Biological Concept Contributions Associated with Conflict}
\label{sec:results_conflict}

\begin{figure}
\centering
\includegraphics[width=\linewidth]{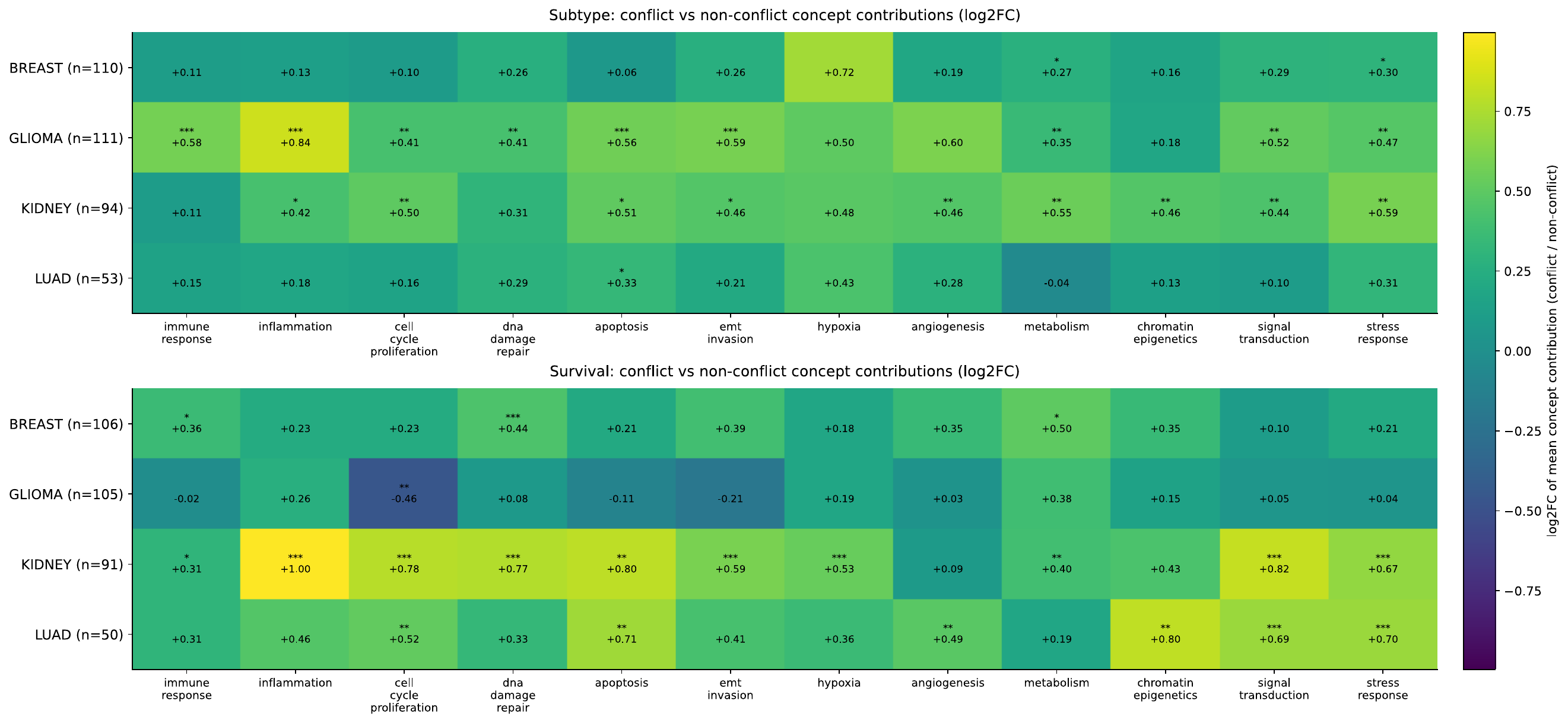}
\caption{Biological concept contributions associated with predictive conflict across four cancer cohorts. Heatmaps show log$_2$ fold-change in mean concept contributions between conflict and non-conflict patients for (A) subtype classification and (B) survival prognosis. Positive values indicate greater mean contributions among conflict patients, while negative values indicate greater contributions among non-conflict patients. The annotated $n$ represents the number of conflict patients. Statistical significance is indicated by * FDR $<0.05$, ** FDR $<0.01$, and *** FDR $<0.001$.}
\label{fig:concept_enrichment}
\end{figure}

The biological concept analysis examines whether patients exhibiting substantial cross modality disagreement also show differences in the biological concepts contributing to their predictions. Figure~\ref{fig:concept_enrichment} presents the differences in mean concept contribution between conflict and non-conflict patients across the four cancer cohorts, separately for subtype classification and survival prognosis. Results are expressed as log$_2$ fold-change, with statistical significance determined using the Mann--Whitney U test and Benjamini--Hochberg false discovery rate correction, as described in Section~\ref{sec:conflict_enrichment}.

\paragraph{Subtype classification.}

The subtype analysis reveals distinct concept contribution patterns across cancer cohorts. GLIOMA exhibits significant increases in several concepts among conflict patients, particularly inflammation (log$_2$FC = +0.84, FDR < 0.001), EMT/invasion (+0.59, FDR < 0.001), immune response (+0.58, FDR < 0.001), and apoptosis (+0.56, FDR < 0.001). These findings indicate that conflicting subtype predictions in GLIOMA are associated with differences in contributions from multiple biological concepts.

KIDNEY also shows significant differences across several concepts, including stress response (+0.59, FDR < 0.01), metabolism (+0.55, FDR < 0.01), apoptosis (+0.51, FDR < 0.05), and cell cycle proliferation (+0.50, FDR < 0.01). In contrast, LUAD exhibits fewer statistically significant associations, with apoptosis showing a positive difference (+0.33, FDR < 0.05). BREAST displays a relatively large positive difference in hypoxia (+0.72), although this association does not reach statistical significance after correction.

\paragraph{Survival prognosis.}

Survival-associated concept contributions exhibit a different pattern, with KIDNEY showing the most widespread significant positive differences. These include inflammation (+1.00, FDR < 0.001), signal transduction (+0.82, FDR < 0.001), apoptosis (+0.80, FDR < 0.01), DNA damage repair (+0.77, FDR < 0.001), and hypoxia (+0.53, FDR < 0.001).

LUAD also shows significant positive differences in several concepts, including chromatin/epigenetics (+0.80, FDR < 0.01), apoptosis (+0.71, FDR < 0.01), stress response (+0.70, FDR < 0.001), and signal transduction (+0.69, FDR < 0.001). In contrast, GLIOMA exhibits a significant negative difference in cell cycle proliferation (-0.46, FDR < 0.01), indicating a lower mean contribution among conflict patients. BREAST shows a significant positive difference in DNA damage repair (+0.44, FDR < 0.001).

\paragraph{Cross-cohort interpretation.}

The results reveal that biological concept contributions associated with predictive conflict differ across cancer cohorts and prediction tasks. Inflammation, apoptosis, and stress-related concepts show positive associations in several settings, while other concepts exhibit cohort-specific patterns or reduced contributions among conflict patients. Notably, the associations are not restricted to a small subset of the predefined vocabulary, indicating that disagreement can involve multiple aspects of the learned biological representations.

These findings suggest that patient level predictive disagreement may contain biologically relevant information rather than representing only random variation in model outputs. However, the observed associations are derived from model-specific concept contributions and cannot independently distinguish biological heterogeneity from technical variation, model uncertainty, or other sources of disagreement.

\section{Discussion}
\label{sec:discussion}

This study presents a conflict-aware neuro-symbolic framework for integrating and interpreting heterogeneous cancer data. Rather than treating multimodal integration solely as a means of improving predictive accuracy, the framework explicitly examines disagreement between modality specific predictions and its associations with biologically grounded representations. The findings demonstrate that predictive disagreement varies across cancer cohorts and clinical tasks, and that patients exhibiting substantial conflict can be characterised through differences in model-derived biological concept contributions.

\paragraph{Predictive performance and cross modality disagreement.}

The unimodal and fused results reveal considerable variation in predictive performance across cancer cohorts and modalities. RCA fusion provides a mechanism for combining heterogeneous evidence through cohort specific reliability, patient level confidence, and agreement between modality predictions. However, fusion does not consistently outperform the strongest individual modality, indicating that increased modality integration does not necessarily translate into improved predictive performance.

More importantly, the disagreement analysis reveals distinct patterns across cohorts and prediction tasks. KIDNEY exhibits comparatively low subtype disagreement, whereas GLIOMA and LUAD show greater variation in survival risk estimates. These differences suggest that the consistency of multimodal evidence depends on both the underlying cancer cohort and the clinical prediction task. By quantifying disagreement explicitly, the framework provides information that would otherwise be obscured when modality predictions are combined into a single output.

\paragraph{Conflict-aware refinement and evidence consistency.}

The refinement experiments further demonstrate the importance of distinguishing predictive performance from agreement between modalities. Subtype refinement produces minimal changes, with only one of 368 high-conflict patients receiving an accepted weight adjustment. In contrast, survival refinement modifies the fusion weights of 282 out of 352 high-conflict patients, resulting in modest disagreement reductions for a subset of cases. Nevertheless, survival discrimination shows mixed changes, including a decline in GLIOMA, demonstrating that greater consistency between modality predictions and the fused consensus does not necessarily improve predictive accuracy.

The deterministic and LLM-guided refinement variants produce equivalent aggregate and patient level disagreement results. Consequently, the current experiments do not establish an additional benefit attributable specifically to LLM guidance. The principal demonstrated contribution of this stage is therefore the constrained adjustment of modality influence rather than an improvement uniquely associated with LLM reasoning. This distinction is important because the refinement mechanism preserves the original unimodal predictions while modifying how their evidence is combined.

\paragraph{Biological associations with predictive conflict.}

The concept level analysis provides further insight into the characteristics of high-conflict patients. Significant differences in predictive contributions are observed across multiple biological concepts, with patterns varying between cancer cohorts and prediction tasks. In GLIOMA, subtype conflict is associated with increased contributions from inflammation, immune response, apoptosis, and EMT/invasion. In KIDNEY, survival conflict exhibits particularly strong positive associations with inflammation, apoptosis, DNA damage repair, and signal transduction. Other cohorts show more selective patterns, including both increased and decreased concept contributions.

Several of these concepts correspond to established cancer hallmarks, including inflammatory signalling, altered cell proliferation, resistance to cell death, and metabolic adaptation~\cite{hanahan2011,hanahan2022}. Their associations with predictive conflict suggest that disagreement may contain biologically relevant information that is not fully represented by fused predictive performance alone.

However, these results reflect differences in contributions within the learned predictive models, rather than direct measurements of pathway activity or biological changes. The observed associations cannot establish whether disagreement originates from biological heterogeneity, technical variation, measurement noise, or limitations of the underlying predictors. Instead, they provide a structured basis for investigating these possible explanations.

\paragraph{Implications for interpretable multimodal modelling.}

Conventional multimodal integration methods often emphasise the construction of shared representations or the optimisation of combined predictions. The proposed framework addresses a complementary objective by retaining modality specific predictions, quantifying their disagreement, and tracing their explanatory contributions to predefined biological concepts.

The combination of concept guided representation learning, RCA fusion, conflict detection, and constrained refinement enables predictive evidence to be examined at both the modality and biological concept levels. Histopathology provides an additional source of evidence reflecting tissue morphology, while molecular modalities capture different aspects of tumour biology. Differences between these representations may contribute to predictive disagreement, although the present analysis does not establish the biological origin of individual conflicts.

These findings support treating cross modality disagreement as an interpretable property of multimodal prediction rather than automatically regarding it as an error to eliminate. Such an approach may help guide future investigations into the reliability and biological relevance of conflicting evidence in cancer prognosis.

\section{Limitations}
\label{sec:limitations}

Several limitations should be considered when interpreting these findings.

First, biological interpretation is constrained by the twelve predefined cancer related concepts and their LLM-assisted feature assignments. Although this structure supports concept level analysis, it may not capture biological mechanisms outside the selected vocabulary. Furthermore, concept assignments have not been independently validated for every molecular feature, and the resulting explanations remain dependent on the quality of the learned representations.

Second, the biological association analysis aggregates the absolute contributions of the ten leading latent features from each available molecular modality. These scores represent model-derived predictive contributions rather than direct biological measurements. Because contributions are summed without normalisation by the number of available modalities, differences in modality coverage may influence patient level concept scores. The analysis also does not adjust for potential clinical or technical confounders. Consequently, the identified associations should be regarded as exploratory rather than causal evidence.

Third, modality reliability is estimated using out-of-fold performance within the same cancer cohorts, while the molecular representations are learned before supervised cross-validation. Therefore, the evaluation does not constitute a fully independent validation of the complete representation learning and fusion pipeline. Differences in subtype composition and modality availability also limit direct comparisons between some unimodal models.

Fourth, RCA confidence measures are derived from predictive probability distributions and should not be interpreted as calibrated uncertainty estimates. Similarly, conflict identification relies on cohort specific percentile thresholds, while the refinement procedure uses predefined agreement penalties and acceptance constraints. These design choices provide a consistent operational definition of conflict but do not establish an optimal threshold or weighting strategy.

Fifth, although the refinement framework supports LLM-guided decisions, the deterministic and LLM-guided variants produce equivalent reported results. The use of deterministic fallback decisions also limits the ability to isolate the contribution of successful LLM reasoning. Additional controlled evaluations are required to determine whether LLM guidance offers benefits beyond deterministic conflict management.

Finally, the framework was evaluated retrospectively using TCGA-derived cancer cohorts. The molecular measurements primarily represent bulk tumour profiles, which may obscure cellular and spatial heterogeneity. External validation, independent biological assessment, and prospective clinical evaluation are necessary to determine the generalisability and clinical relevance of the observed conflict patterns.

\section{Conclusion}
\label{sec:conclusion}
This study introduced a conflict-aware neuro-symbolic framework integrating concept guided representation learning, Reliability, Confidence and Agreement fusion, patient level conflict detection, and constrained weight refinement for cancer subtype classification and survival prognosis. Across four TCGA-derived cancer cohorts, the framework identified heterogeneous patterns of cross modality disagreement and demonstrated that high-conflict patients exhibit differences in model-derived biological concept contributions.

The refinement analysis further showed that modality influence can be adjusted for selected high-conflict patients, particularly in survival prognosis, although disagreement reduction did not consistently improve predictive performance. The results therefore highlight the importance of distinguishing the integration of conflicting evidence from the optimisation of prediction accuracy.

Overall, the findings suggest that cross modality disagreement may provide an additional source of interpretable information in multimodal cancer modelling. Rather than automatically suppressing conflicting predictions, systematically characterising their magnitude and biological associations offers a complementary direction for developing more transparent and clinically relevant multimodal decision support systems.

% Numbered list
% Use the style of numbering in square brackets.
% If nothing is used, default style will be taken.
%\begin{enumerate}[a)]
%\item 
%\item 
%\item 
%\end{enumerate}  

% Unnumbered list
%\begin{itemize}
%\item 
%\item 
%\item 
%\end{itemize}  

% Description list
%\begin{description}
%\item[]
%\item[] 
%\item[] 
%\end{description}  

% Uncomment and use as the case may be
%\begin{theorem} 
%\end{theorem}

% Uncomment and use as the case may be
%\begin{lemma} 
%\end{lemma}

%% The Appendices part is started with the command \appendix;
%% appendix sections are then done as normal sections
%% \appendix

% To print the credit authorship contribution details

% Author contributions
\printcredits

% References

\end{document}